\documentclass[letterpaper]{article} 
\usepackage{aaai2027}  
\usepackage[hyphens]{url}  
\usepackage{graphicx} 
\usepackage{natbib}  
\usepackage{caption} 
\usepackage{algorithm}
\usepackage{algorithmic}

\usepackage{newfloat}
\usepackage{listings}
\DeclareCaptionStyle{ruled}{labelfont=normalfont,labelsep=colon,strut=off} 
\floatstyle{ruled}
\newfloat{listing}{tb}{lst}{}
\floatname{listing}{Listing}

\usepackage{booktabs}

\usepackage{amsthm}
\usepackage{amssymb}
\usepackage{amsmath}
\usepackage{multirow}
\usepackage{graphicx}
\newtheorem{definition}{Definition}
\newtheorem{theorem}{Theorem}
\newtheorem{assumption}{Assumption}
\newtheorem{corollary}{Corollary}
\newtheorem{lemma}{Lemma}

\newtheorem{remark}{Remark}

\title{Rethinking Masking Policies for Federated Masked Image Modeling \\ under Data Heterogeneity}
\author {
    Xuanyu Chen\textsuperscript{\rm 1},
    Shuai Wang,
    Nan Yang\textsuperscript{\rm 1}$^{*}$,
    Dong Yuan\textsuperscript{\rm 1}\thanks{Nan Yang and Dong Yuan are Corresponding Authors. }
}
\affiliations {
    \textsuperscript{\rm 1}The University of Sydney, Sydney, Australia\\
    xuanyu.chen@sydney.edu.au, wangshuai282615@163.com, n.yang@sydney.edu.au,  dong.yuan@sydney.edu.au
}

\begin{document}

\maketitle

\begin{abstract}
Masked image modeling (MIM) enables effective representation learning from distributed unlabeled data, but its behavior under heterogeneous federated environments remains insufficiently understood. Existing federated MIM methods largely inherit random masking from centralized training, overlooking the inconsistency that independently sampled masks may introduce across non-IID clients. We theoretically analyze the role of masking and show that masking-dependent deviation governs worst-case semantic representability and representation sensitivity, establishing masking as a key factor in federated MIM robustness. We further demonstrate that deviation-aware guided masking achieves a more favorable worst-case semantic representability bound than random masking. Motivated by this finding, we propose FedProtoMask, a plug-and-play framework combining Prototype-Guided Masking and Adaptive Reconstruction Weighting. The former coordinates client-side mask construction using aggregated semantic prototypes, while the latter adaptively reweights patch-level reconstruction losses. Experiments across various non-IID settings show that FedProtoMask outperforms leading federated self-supervised learning methods and consistently improves existing federated MIM frameworks as an add-on.
\end{abstract}

\begin{links}
    \link{Code}{github.com/xuanyuLawrence/FedProtoMask}
    \link{AAAI Version}{https://aaai.org/example/}
\end{links}

\section{Introduction}
Masked image modeling (MIM) has emerged as a powerful paradigm for visual self-supervised learning (SSL). Representative methods such as BEiT \cite{bao2021beit}, MAE \cite{he2022masked}, and SimMIM \cite{xie2022simmim} learn transferable visual representations by masking a portion of the input image and reconstructing the missing content from the remaining visible patches. By removing the dependence on manual annotations, MIM enables effective representation learning from large-scale unlabeled visual data and has achieved strong performance across a wide range of downstream vision tasks. In real-world applications, however, such data are often distributed across personal devices, edge nodes, and organizations, where privacy and data-ownership constraints prevent direct data centralization \cite{verbraeken2020survey}. Federated learning (FL) provides a natural solution by allowing multiple clients to collaboratively train a shared model without exchanging their raw data \cite{mcmahan2017communication,zhang2021survey}. Combining MIM with federated learning therefore offers a promising way to exploit decentralized and unlabeled visual data, and has recently attracted growing attention in federated representation learning.

Research along this direction has primarily sought to overcome two practical barriers: the limited computational resources available at clients and the non-independent and non-identically distributed (non-IID) nature of local data \cite{zhu2021federated}. Existing studies have accordingly introduced methodological adaptations that either reduce the burden of local masked learning through more efficient architectures and training strategies \cite{wu2025eftvit, yang2023fedmae}, or improve the learning objectives and aggregation procedures to better accommodate heterogeneous clients \cite{dai2025fedata, yan2023label}. More recently, Chen et al. advanced this line of research beyond empirical method design by theoretically studying federated SSL under non-IID data \cite{chen2026understanding}. Their analysis compares MIM with contrastive learning \cite{liu2021self}, another major paradigm in SSL, and characterizes the representation advantage of MIM in heterogeneous environments. This progress provides an important step toward understanding not only how federated MIM can be improved, but also why it behaves differently from other self-supervised paradigms. Nevertheless, the analysis remains at the paradigm level, treating MIM as a whole without further examining its internal learning mechanisms. In particular, existing federated approaches largely inherit random masking from centralized MIM, leaving the specific role of masking under heterogeneous client data unexplored.

\begin{figure}[t]
\centering
\includegraphics[width=0.99\linewidth, height=5.5cm]{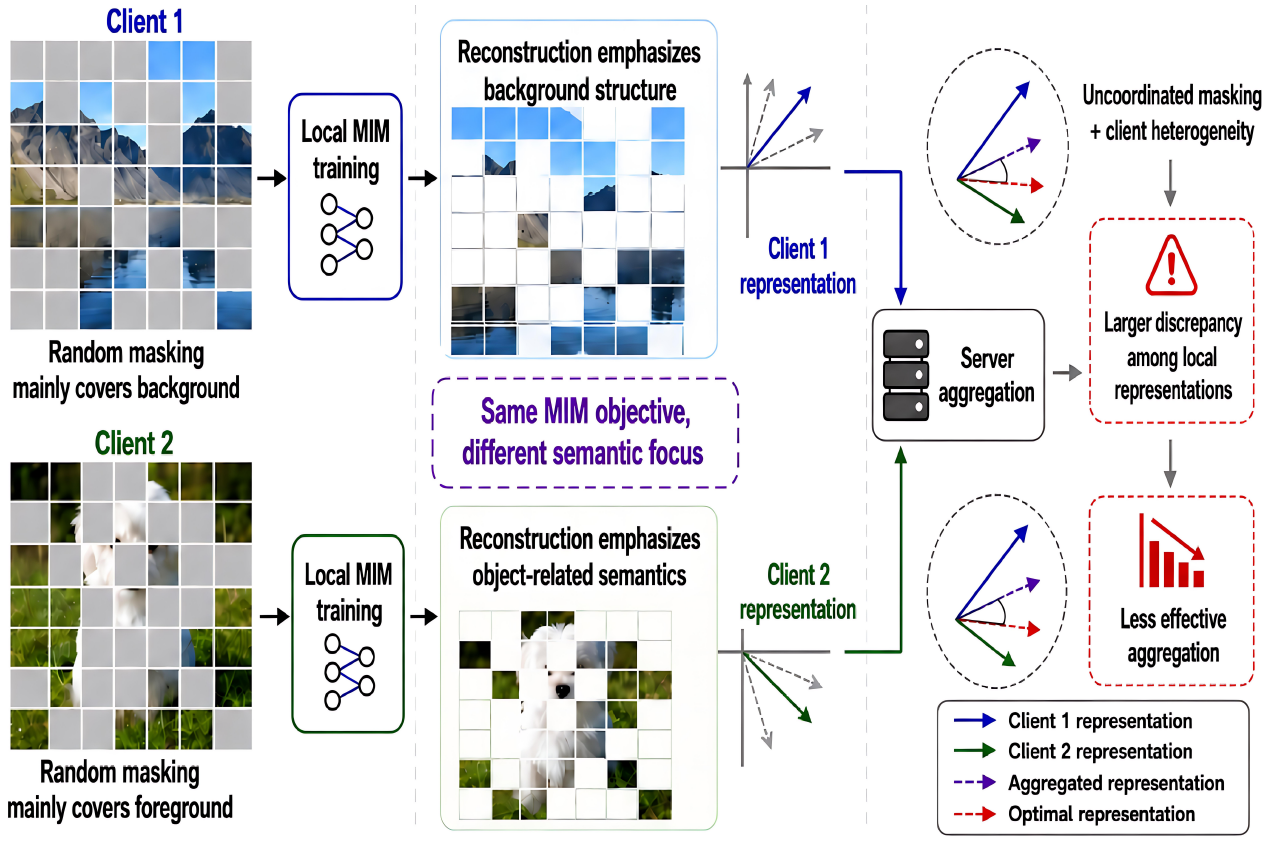} 
\caption{\textbf{Illustration of masking inconsistency in federated MIM.} Random masking on clients may bias local reconstruction toward different semantic content, resulting in discrepant local representations and suboptimal aggregation.}
\label{fig:motivation}
\end{figure}

This omission is particularly important because masking is not merely an auxiliary operation in MIM: it directly determines which visual content is exposed to the encoder and which content is emphasized by the reconstruction objective. In centralized training, random masks are sampled over a large and unified data distribution, allowing the effects of individual mask realizations to be averaged throughout optimization \cite{he2022masked}. The situation becomes more complicated in FL, where masking is performed independently on clients whose local data already exhibit distinct semantic biases. As illustrated in Figure~\ref{fig:motivation}, one client may happen to mask primarily background regions, causing its reconstruction process to emphasize background structures, while another may mask more foreground object regions and consequently place greater emphasis on object-related semantics. Although both clients optimize the same MIM objective, they may therefore produce local updates with substantially different semantic focuses. When combined with the inherent heterogeneity of client data, such uncoordinated masking may further enlarge the discrepancy among locally learned representations and reduce the effectiveness of model aggregation. These observations call for rethinking the masking policies inherited from centralized MIM and lead to a fundamental question: \textbf{\textit{Does masking affect representation learning in federated MIM under heterogeneous client data, and can a better masking policy mitigate the resulting inconsistency?}}

To answer this question, we develop a masking-specific theoretical analysis of federated MIM under heterogeneous data, characterizing how the masking policy enters its worst-case representation guarantee. Our analysis finds that masking-dependent deviation governs the semantic representability bound and the resulting sensitivity to data heterogeneity, establishing masking as a fundamental factor in the non-IID robustness of federated MIM. Moreover, we show that deviation-aware guided masking yields a more favourable worst-case semantic representability guarantee than random masking. Motivated by these findings, we move beyond independently sampled random masks and propose FedProtoMask, a plug-and-play framework that coordinates local masked learning using shared semantic information. FedProtoMask consists of two complementary components: Prototype-Guided Masking uses aggregated semantic prototypes to guide client-side mask construction, while Adaptive Reconstruction Weighting adjust the contribution of individual patches to the reconstruction loss by an attention-based mechanism. Our experiments show that FedProtoMask delivers improvements over state-of-the-art federated SSL methods under non-IID data and can be integrated into existing federated MIM frameworks to enhance performance, providing empirical support for our theoretical results.


In summary, our main contributions are as follows:
\begin{enumerate}
    \item We reveal the overlooked role of masking in federated MIM and establish its theoretical connection to representation robustness under heterogeneous client data.
    \item We establish a theoretical guarantee showing that deviation-aware guided masking leads to a more favorable worst-case representability than random masking.
    \item We introduce FedProtoMask, a plug-and-play framework that combines Prototype-Guided Masking with Adaptive Reconstruction Weighting for improving federated MIM.
    \item Comprehensive evaluation on various non-IID settings shows that FedProtoMask outperforms leading federated SSL baselines and consistently enhances existing federated MIM methods when used as an add-on.
\end{enumerate}

\section{Related Work}

\textbf{Masked Image Modelling.}
MIM has become a prominent visual SSL paradigm, with representative methods differing mainly in reconstruction targets and architecture. BEiT predicts discrete visual tokens \cite{bao2021beit}, MAE reconstructs raw pixels with an asymmetric encoder-decoder \cite{he2022masked}, and SimMIM adopts a lightweight reconstruction head with random masking \cite{xie2022simmim}. Since masking determines both the encoder input and reconstruction target, recent studies have explored more informative policies based on teacher attention \cite{kakogeorgiou2022hide}, learned visual parts \cite{feng2023evolved}, patch difficulty \cite{wang2023hard}, and evolving semantic clusters \cite{shin2024self}. However, these methods focus on centralized training and do not consider how independently generated masks interact with heterogeneous client data. We extend this direction to federated MIM by theoretically analyzing masking under client heterogeneity and introducing globally coordinated mask construction.

\noindent\textbf{Federated Self-Supervised Learning.}
Federated SSL learns representations from distributed unlabeled data, but heterogeneity can produce inconsistent local representations. Existing methods mainly adapt contrastive learning through divergence-aware updating and aggregation \cite{zhuang2021collaborative,zhuang2021divergence,rehman2023dawa} or local-to-global representation coordination \cite{liao2024rethinking}, while recent non-contrastive approaches increasingly adopt MIM. Theoretical studies have shown the robustness advantages of self-supervision over supervised learning under decentralized non-IID data \cite{wang2022does} and of MIM over contrastive learning in federated settings \cite{chen2026understanding}. These analyses compare learning paradigms rather than their internal mechanisms. Our work instead studies masking as a distinct factor governing the representation robustness of federated MIM.

\section{Understanding Masking in Federated MIM}
\label{sec:understand}
In this section, we begin to address the fundamental question raised above through a theoretical study of the influence of masking in representation learning. We first formulate federated MIM under heterogeneous client data and a general masking policy, and then investigate whether masking can affect its robustness to data heterogeneity.

\subsection{Problem Formulation}

\begin{figure}[t]
\centering
\includegraphics[width=0.9\linewidth]{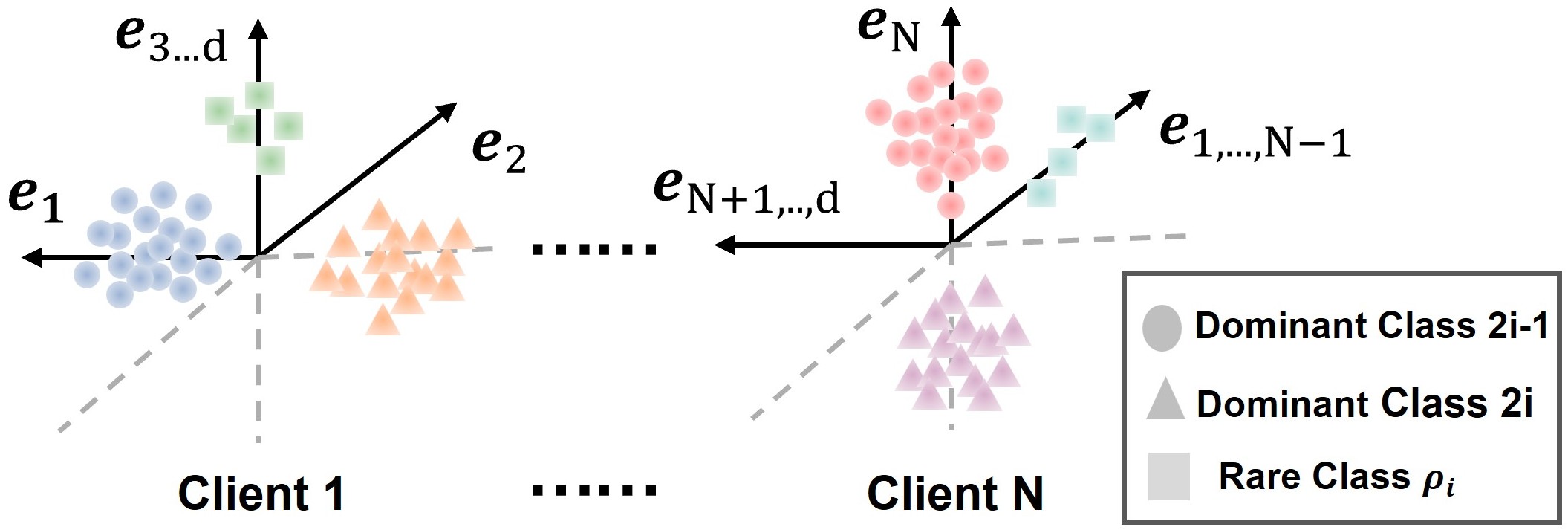} 
\caption{\textbf{Non-IID data formulation across clients.}}
\label{fig:data_model}
\end{figure}

\noindent\textbf{Federated Setting with Heterogeneous Data.}
To formalize this setting, we consider a federated system with $N$ clients, where client $i\in[N]$ holds a local dataset $D_i$ drawn from an underlying distribution $\mathcal{D}_i$. The global data distribution is defined as $\mathcal{D}=\frac{1}{N}\sum_{i=1}^{N}\mathcal{D}_i$. Since local data are collected independently, the client distributions may differ substantially in their semantic composition. Following prior theoretical studies of SSL under distributed non-IID data~\cite{wang2022does,liu2022self,chen2026understanding}, we adopt a simplified but rigorous latent-class model to capture such client-specific semantic skew. Specifically, the model contains $2N$ latent classes. Each client $i$ is dominated by two client-unique classes indexed by $2i-1$ and $2i$, together with a single rare class $\rho_i\in[2N]\setminus\{2i-1,2i\}$. Let $e_1,\ldots,e_d$ denote the standard basis vectors of $\mathbb{R}^d$, where $2N\le d$. Samples from the two dominant classes are generated as $x^{(2i-1)}
=
e_i
-
\sum_{\substack{k=1, k\neq i}}^{N}
q^{(2i-1,k)}\tau e_k
+
\mu\xi^{(2i-1)}$, $x^{(2i)}
=
-e_i
-
\sum_{\substack{k=1, k\neq i}}^{N}
q^{(2i,k)}\tau e_k
+
\mu\xi^{(2i)}$,
while samples from the rare class follow $x^{(\rho_i)}
=
e_{\rho_i}
+
\mu\xi^{(\rho_i)}$. Here, $\tau>0$ controls cross-client semantic interference, $q^{(\cdot,k)}\in\{0,1\}$ denotes an independently sampled Bernoulli indicator, and $\mu\xi$ represents Gaussian noise with $\xi\sim\mathcal{N}(0,I_d)$. The two dominant classes contain the same polynomial number of samples in $d$, whereas the rare class contains only $O(d^\alpha)$ samples for some $\alpha\in(0,1)$. Figure~\ref{fig:data_model} provides an illustration of this heterogeneous data construction. Consequently, each client is strongly concentrated on its own dominant semantic direction while retaining only limited coverage of other semantics, yielding a tractable model of heterogeneity.

\noindent\textbf{Federated MIM under a General Masking Policy.}
Given the heterogeneous client distributions defined above, we next formulate federated MIM under a general masking policy. For an input $x\in\mathbb{R}^{d}$, let $m\in\{0,1\}^{d}$ denote a binary mask, where $m_j=1$ indicates that the $j$-th entry is visible and $m_j=0$ indicates that it is masked. We use $\pi$ to denote the policy governing the sampling of $m$, and define $x_{\mathrm{vis}}=x\odot m$ and $x_{\mathrm{msk}}=x\odot(1-m)$,
where $\odot$ denotes the Hadamard product. Different masking strategies are represented by different choices of $\pi$. Following standard MIM \cite{he2022masked}, an encoder $f_e$ extracts representations from the visible input, while a decoder $f_d$ reconstructs the masked content. Under policy $\pi$, the local reconstruction objective on client $i$ is
\begin{equation}
\small
\mathcal{L}^{(i),\pi}_{\mathrm{rec}}
=
\mathbb{E}_{x\sim\mathcal{D}_i}
\mathbb{E}_{m\sim\pi}
\left[
\left\|
f_d\!\left(f_e(x_{\mathrm{vis}})\right)
-
x_{\mathrm{msk}}
\right\|_2^2
\right].
\end{equation}
Although this objective directly describes MIM training, the coupled encoder--decoder mapping is less transparent for analyzing the learned representation space. Following the alignment interpretation of MIM~\cite{zhang2022mask,kong2019mutual,chen2026understanding}, we therefore adopt a linear encoder $W\in\mathbb{R}^{c\times d}$ and replace each local reconstruction objective with a tractable alignment-style surrogate.

Since FL requires server aggregation for each communication round, the federated objective is then obtained by averaging these local surrogate objectives across all clients:
\begin{equation}
\small
\begin{aligned}
\mathcal{L}^{\pi}_{\mathrm{FedMIM}}(W)
&=
-
\frac{1}{N}
\sum_{i=1}^{N}
\mathbb{E}_{x\sim\mathcal{D}_i}
\mathbb{E}_{m\sim\pi} \\
&\quad
\left[
\left(Wx_{\mathrm{vis}}\right)^{\top}
\left(Wx_{\mathrm{msk}}\right)
\right]
+
\frac{1}{2}
\left\|
W^{\top}W
\right\|_{F}^{2}.
\end{aligned}
\end{equation}
A regularization term is further appended to yield a well-posed quadratic objective and enable direct analysis of the encoder subspace. This formulation allows us to study how the choice of $\pi$ changes the semantic structure retained by the learned representation. For clarity, we present only the essential formulation here and defer the complete problem setup and technical assumptions for our analysis to the appendix.

\subsection{Can Masking Affect Non-IID Robustness?}

With the above problem formulation, we can now formally address the fundamental question of whether masking influences the representations learned by federated MIM. Before proceeding with the analysis, we introduce a key measure that characterizes how well the learned encoder preserves different semantic directions.

\begin{definition}[Representability Vector]
\label{def:representability_vector}
Let $\mathcal{S}_W=\operatorname{row}(W)\subseteq\mathbb{R}^d$ denote the row space of the linear encoder $W$. The representability vector of $W$ is defined as
\begin{equation}
\small
\mathbf{r}(W)
=
\left[
\left\|\Pi_{\mathcal{S}_W}(e_1)\right\|_2^2,
\ldots,
\left\|\Pi_{\mathcal{S}_W}(e_d)\right\|_2^2
\right]^\intercal,
\end{equation}
where $\Pi_{\mathcal{S}_W}(e_k)$ denotes the orthogonal projection of $e_k$ onto $\mathcal{S}_W$ for $k\in[d]$. Equivalently, if $\{v_1,\ldots,v_c\}$ is an orthonormal basis of $\mathcal{S}_W$, then
\begin{equation}
\small
\left\|\Pi_{\mathcal{S}_W}(e_k)\right\|_2^2
=
\sum_{j=1}^{c}
\left(e_k^\intercal v_j\right)^2.
\end{equation}
\end{definition}

Here we follow the prior work \cite{zhang2022mask,kong2019mutual,chen2026understanding} to define the representability vector. Each entry $r_k(W)\in[0,1]$ measures how strongly the learned feature subspace preserves the data-generating direction $e_k$. A value close to one indicates that the corresponding semantic direction is well represented, whereas a smaller value reflects weaker coverage by the encoder subspace. Under our heterogeneous construction, the dominant directions $\{e_i\}_{i=1}^{N}$ correspond to client-specific semantics. The representability vector therefore provides a coordinate-wise description of how effectively the global model preserves the semantic information associated with different clients. Having specified the representation quantity of interest, we start to analyze how the masking policy enters the federated MIM objective. The following lemma gives a general upper bound that separates the masking-dependent deviation from the remaining terms.

\begin{lemma}[General Upper Bound for FedMIM]
\label{lem:fedmim_upper_bound}
For any masking policy $\pi$, any fixed embedding matrix
$W\in\mathbb{R}^{c\times d}$, and any $\zeta>0$, the global FedMIM objective is upper bounded as
\begin{equation}
\small
\begin{aligned}
& \mathcal{L}_{\mathrm{FedMIM}}^{\pi}(W) \le
-
\frac{1}{2N}
\sum_{i=1}^{N}
\mathbb{E}_{x\sim\mathcal{D}_i}
\left[
\mathbf{v}_x^{\intercal}
W^{\intercal}W
\mathbf{v}_x
\right]
\\
&+
\frac{1+\zeta}{2N}
\sum_{i=1}^{N}
\mathbb{E}_{x\sim\mathcal{D}_i}
\mathbb{E}_{m\sim\pi}
\left[
\Phi(x,m;W)
\right]
\\
&+
\frac{1}{2}
\left(
1+\frac{1}{\zeta}
\right)
\operatorname{tr}
\left(
W^{\intercal}W
\cdot
\left\|
\bar{\mathbf{v}}
\right\|_2^2 I
\right)
+
\frac{1}{2}
\left\|
W^{\intercal}W
\right\|_F^2 ,
\end{aligned}
\end{equation}
where
$\mathbf{v}=\operatorname{vec}(\cdot)$,
$\bar{\mathbf{v}}
=
\frac{1}{N}
\sum_{i=1}^{N}
\mathbb{E}_{x\sim\mathcal{D}_i}
[\mathbf{v}_x]$, and \\ $\Phi(x,m;W) =\left(
\mathbf{v}_x-\bar{\mathbf{v}}
\right)^{\intercal}
\operatorname{diag}(\mathbf{v}_m)
W^{\intercal}W
\operatorname{diag}(\mathbf{v}_m)
(\mathbf{v}_x \\ -\bar{\mathbf{v}}
)  +
\left(
\mathbf{v}_x-\bar{\mathbf{v}}
\right)^{\intercal}
\operatorname{diag}(\mathbf{v}_{1-m})
W^{\intercal}W 
\operatorname{diag}(\mathbf{v}_{1-m})
\left(
\mathbf{v}_x-\bar{\mathbf{v}}
\right).$
\end{lemma}

Lemma~\ref{lem:fedmim_upper_bound} provides a compact control of the FedMIM objective. Complete proofs of our theoretical results can be found in the appendix. In particular, the masking policy appears explicitly through $\Phi(x,m;W)$, which measures the deviation from the global data mean retained in the visible and masked components. This upper bound establishes the analytical link needed to study how different choices of $\pi$ may affect the resulting representation. Building on Lemma~\ref{lem:fedmim_upper_bound}, we derive a coordinate-wise representability guarantee for the encoder learned under an arbitrary masking policy.

\begin{theorem}[Representability of Policy-Induced FedMIM]
\label{theorem_rep_fedmim_policy}
Under the established heterogeneous federated setup, let
$N=\Theta(d^{\frac{1}{20}})$,
$\tau=d^{\frac{1}{5}}$, and
$\mu=d^{-\frac{1}{5}}$.
For FedMIM trained with a masking policy $\pi$, let
$\mathbf{r}^{\pi}
=
[r_1^\pi,\ldots,r_d^\pi]^\intercal$
denote the representability vector induced by the row space of the optimal embedding matrix $W$.
Then, with high probability, for any dominant coordinate $k\in[N]$,
\begin{equation}
\label{eq_theorem_rep_fedmim_policy}
\small
\begin{aligned}
&1 \ge r_k^\pi \ge  1
-
\frac{
e_k^{\intercal}
\mathbf M_{\mathrm{dev}}^\pi
e_k
+
O(d^{-\frac{2}{5}})
}{
\frac{1}{2}d^{\frac{2}{5}}
-
\frac{1}{2}d^{\frac{7}{20}}
+
\frac{1}{2}d^{-\frac{1}{20}}
+
O(d^{-\frac25})
},
\end{aligned}
\end{equation}
where $\mathbf M_{\mathrm{dev}}^\pi = \frac{1+\zeta}{2N}
\sum_{i=1}^{N}
\mathbb{E}_{x\sim\mathcal D_i}
\mathbb{E}_{m\sim\pi} [
\operatorname{diag}(\mathbf v_m)
(\mathbf v_x-\bar{\mathbf v})
(\mathbf v_x-\bar{\mathbf v})^{\intercal}
\operatorname{diag}(\mathbf v_m)
+
\operatorname{diag}(\mathbf v_{1-m})
(\mathbf v_x-\bar{\mathbf v})
(\mathbf v_x-\bar{\mathbf v})^{\intercal}
\operatorname{diag}(\mathbf v_{1-m})].$
\end{theorem}

Theorem~\ref{theorem_rep_fedmim_policy} provides two central insights about the nature of federated MIM:  
\begin{itemize}
    \item First, the lower bound of $r_k^\pi$ explicitly depends on the masking policy through the coordinate-wise deviation
    $e_k^\intercal\mathbf{M}_{\mathrm{dev}}^\pi e_k$.
    Hence, even under the same client distributions and learning objective, changing $\pi$ can alter how strongly the learned encoder preserves a dominant semantic direction. This formally confirms that masking is not neutral to representation learning in federated MIM.
    \item Second, the theorem further characterizes this relationship from a worst-case guarantee perspective. In particular, the policy-dependent deviation determines the minimum representability guaranteed for each dominant semantic direction, where larger deviation leads to weaker guarantees and a higher risk that client-specific semantics are insufficiently represented. The resulting characterization provides a direct link between masking policies $\pi$ and the robustness of federated MIM through worst-case semantic representability.
\end{itemize}

\subsection{Implication: Deviation-aware Guided Masking}

The previous analysis establishes that the masking policy affects federated MIM robustness through the policy-induced deviation. This finding answers the first part of our fundamental question and suggests that reducing such deviation may provide a promising direction for improving representation robustness under heterogeneous client data. We therefore investigate whether a masking policy that is aware of cross-client deviation can achieve a stronger worst-case representability guarantee than random masking.

To this end, we formulate a deviation-aware guided masking policy that preserves stochastic exploration while favoring masks with smaller global-deviation-aware scores. Let $\pi^R$ denote the random masking policy and define
\begin{equation}
\small
\bar{\Phi}^{R}(x;W)
=
\mathbb{E}_{m\sim\pi^R}
\left[
\Phi(x,m;W)
\right].
\end{equation}
The guided policy is modelled as
\begin{equation}
\label{eq_guided_policy}
\small
\pi^G(m\mid x)
=
\pi^R(m)
\left[
1+
\kappa
\left(
\bar{\Phi}^{R}(x;W)
-
\Phi(x,m;W)
\right)
\right],
\end{equation}
where $\kappa>0$ controls the guidance strength within the feasible range of probability reweighting. This construction increases the probability of masks with smaller deviation scores while reducing to random masking when all candidate masks receive identical scores. Based on this policy-level formulation, we derive the following comparison result.

\begin{corollary}
\label{cor_guided_vs_random}
\textnormal{((Deviation-aware Guided Masking Improves the Worst-Case Representability Guarantee).}
Under the same setting as Theorem~\ref{theorem_rep_fedmim_policy}, let $\Delta^\pi(W)=\operatorname{tr}\left(
W^{\intercal}W\mathbf{M}_{\mathrm{dev}}^\pi\right)$ be the effective policy-induced deviation. Using the policy-independent control relation
\begin{equation}
\small
e_k^{\intercal}
\mathbf{M}_{\mathrm{dev}}^\pi
e_k
\le
C_\Delta
\Delta^\pi(W),
\end{equation}
where $C_\Delta>0$ is independent of the masking policy, the effective representability lower bound for $k\in[N]$ is
\begin{equation}
\small
r_k^\pi
\ge
\mathcal{R}^\pi
=
1
-
\frac{
C_\Delta\Delta^\pi(W)
+
O(d^{-\frac{2}{5}})
}{
\frac{1}{2}d^{\frac{2}{5}}
-
\frac{1}{2}d^{\frac{7}{20}}
+
\frac{1}{2}d^{-\frac{1}{20}}
+
O(d^{-\frac{2}{5}})
}.
\end{equation}
Comparing the guided policy $\pi^G$ with the random masking policy $\pi^R$, we further obtain
\begin{equation}
\small
\mathcal{R}^G-\mathcal{R}^R
=
\frac{
C_\Delta
\left(
\Delta^R(W)-\Delta^G(W)
\right)
}{
\frac{1}{2}d^{\frac{2}{5}}
-
\frac{1}{2}d^{\frac{7}{20}}
+
\frac{1}{2}d^{-\frac{1}{20}}
+
O(d^{-\frac{2}{5}})
}
\ge
0.
\end{equation}
\end{corollary}

Corollary \ref{cor_guided_vs_random} demonstrates that assigning higher probability to lower-deviation masks reduces the effective policy-induced deviation in the representation bound. Consequently, the worst-case semantic representability guarantee is improved for client-dominant directions, reducing the risk that learned representations become biased toward only a subset of client semantics. These results indicate that coordinating mask selection according to shared semantic information provides a principled direction for mitigating masking inconsistency under heterogeneous federated data.

\begin{figure*}[t]
\centering
\includegraphics[width=0.99\linewidth, height=7cm]{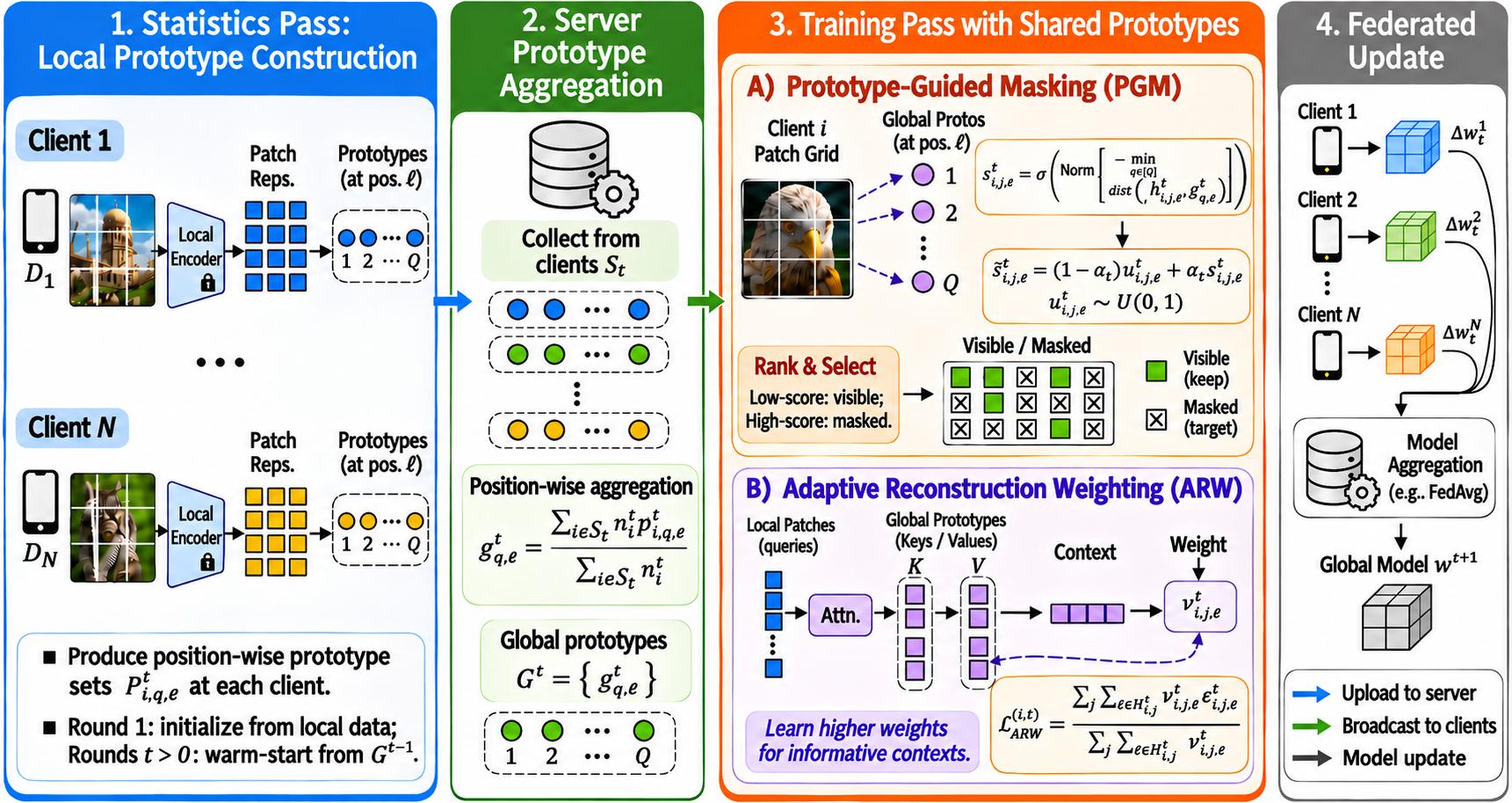} 
\caption{\textbf{Overview of FedProtoMask.} For each communication round, position-wise client prototypes are aggregated into shared global prototypes in the statistics pass, which are then used to guide PGM and ARW during the training pass.}
\label{fig:method}
\end{figure*}


\section{FedProtoMask: A Plug-and-Play Add-on}
\label{sec:method}

Building on the above insights, we introduce FedProtoMask, a plug-and-play add-on for federated MIM that combines Prototype-Guided Masking (PGM) and Adaptive Reconstruction Weighting (ARW). Figure~\ref{fig:method} illustrates the overall workflow, and our algorithm is summarized in the appendix.

\subsection{Prototype-Guided Masking}


Following the deviation-aware principle, PGM replaces random masking with a globally informed policy. While the ideal policy in Eq.(\ref{eq_guided_policy}) relies on the global-deviation score $\Phi(x,m;W)$, evaluating this quantity for candidate masks is impractical in federated settings. Therefore, PGM leverages shared global prototypes as a tractable semantic-consistency reference to coordinate local mask selection across heterogeneous clients. Each communication round contains a statistics pass to construct and aggregate client prototypes, followed by a training pass in which shared prototypes guide local mask generation. During the statistics pass, each selected client extracts patch representations from local data. Let $h_{i,j,\ell}^t$ denote the representation of patch $\ell\in[L]$ from sample $j$ on client $i$ at round $t$. To preserve spatial correspondence, each client maintains $Q$ prototypes per patch position and refines them through nearest-center assignment and centroid updates:
\begin{equation}
\label{eq:prototype_update}
\small
p_{i,q,\ell}^{t}
=
\frac{
\sum_{j}
\mathbb{I}\!\left(a_{i,j,\ell}^{t}=q\right)
h_{i,j,\ell}^{t}
}{
\sum_{j}
\mathbb{I}\!\left(a_{i,j,\ell}^{t}=q\right)
+\epsilon
},
\end{equation}
where
$a_{i,j,\ell}^{t}
=
\arg\min_{q\in[Q]}
\operatorname{dist}
\left(
h_{i,j,\ell}^{t},
\widetilde{p}_{i,q,\ell}^{t}
\right)$.
In the first round, local prototypes are independently initialized from client patch representations and aggregated by index. In subsequent rounds, they are warm-started from the previous global centers to maintain consistent prototype indices during refinement. The $\epsilon$-stabilized denominator in Eq.(\ref{eq:prototype_update}) prevents division by zero for empty clusters. Each client then uploads its refined prototypes and local sample count. The server performs sample-weighted aggregation:
\begin{equation}
\small
g_{q,\ell}^{t}
=
\frac{
\sum_{i\in\mathcal{S}_{t}}
n_{i}^{t}p_{i,q,\ell}^{t}
}{
\sum_{i\in\mathcal{S}_{t}}
n_{i}^{t}
},
\end{equation}
where $S_t$ is the participating client set and $n_i^t$ is the sample count at client $i$. We denote the global prototype set by $G^t={g_{q,\ell}^t}_{q=1,\ell=1}^{Q,L}$, providing a shared reference across clients.

Next, during the training pass, each local patch is compared with global prototypes at the same position. Its guided masking score is
\begin{equation}
s_{i,j,\ell}^t =
\sigma\left(
\operatorname{Norm}\left[
-\min_{q\in[Q]}
\operatorname{dist}
\left(h_{i,j,\ell}^t,g_{q,\ell}^t\right)
\right]
\right),
\end{equation}
where $\operatorname{Norm}[\cdot]$ standardizes patch scores within each image and $\sigma(\cdot)$ is the sigmoid function. A larger score indicates stronger agreement between local patch representations and shared global prototypes, providing a common semantic reference for masking decisions across clients. To preserve stochastic exploration, the guided score is mixed with uniform noise:
\begin{equation}
\tilde{s}_{i,j,\ell}^t
=
(1-\alpha_t)u_{i,j,\ell}^t
+
\alpha_t s_{i,j,\ell}^t,
\end{equation}
where $u_{i,j,\ell}^t\sim\mathcal{U}(0,1)$ and $\alpha_t=\alpha_0\frac{1+\cos(\pi t/(T-1))}{2}$. Given masking ratio $p_{\mathrm{mask}}$, the $\lfloor(1-p_{\mathrm{mask}})L\rfloor$ patches with the smallest scores remain visible, while the others become reconstruction targets. As $\alpha_t$ decays, mask selection shifts from prototype guidance toward random exploration. Thus, PGM changes only the patch-ranking criterion while preserving the original MIM pipeline.

\subsection{Adaptive Reconstruction Weighting}


While PGM determines which patches are selected as reconstruction targets, the standard MIM objective overlooks that different patches may contribute unequally to shared semantic structure under non-IID client data. ARW addresses this limitation by using global prototypes to estimate patch-specific reconstruction priorities during training. As ARW reuses the prototype set broadcast for PGM, it requires no extra client-to-server communication.


For each local patch representation $h_{i,j,\ell}^t$, ARW applies position-wise attention over the $Q$ global prototypes at the same position. The local patch is projected as a query, and the prototypes as keys and values:
\begin{equation}
\small
\tilde{q}_{i,j,\ell}^{t}
=
A_{\mathrm{q}}h_{i,j,\ell}^{t}, \quad
\tilde{k}_{q,\ell}^{t}
=
A_{\mathrm{k}}g_{q,\ell}^{t}, \quad
\tilde{v}_{q,\ell}^{t}
=
A_{\mathrm{v}}g_{q,\ell}^{t},
\end{equation}
where $A_{\mathrm{q}}$, $A_{\mathrm{k}}$, and $A_{\mathrm{v}}$ are learnable projections. The resulting prototype-conditioned context is
\begin{equation}
\small
\mathbf{o}_{i,j,\ell}^{t}
=
\sum_{q=1}^{Q}
\frac{
\exp\left(
(\tilde{q}_{i,j,\ell}^{t})^{\intercal}
\tilde{k}_{q,\ell}^{t}/\sqrt{d_a}
\right)
}{
\sum_{q'=1}^{Q}
\exp\left(
(\tilde{q}_{i,j,\ell}^{t})^{\intercal}
\tilde{k}_{q',\ell}^{t}/\sqrt{d_a}
\right)
}
\tilde{v}_{q,\ell}^{t},
\end{equation}
where $d_a$ is the attention dimension. This context is mapped to a scalar reconstruction weight:
\begin{equation}
\small
\nu_{i,j,\ell}^{t}
=
1+
\sigma
\left(
\operatorname{Norm}
\left[
\psi_{\mathrm{w}}
\left(
\mathbf{o}_{i,j,\ell}^{t}
\right)
\right]
\right),
\end{equation}
where $\psi_w(\cdot)$ is a lightweight weighting head. The residual formulation maintains positive, bounded weights, preserving the contribution of every reconstruction target while adaptively emphasizing patches with higher prototype-conditioned priorities.

Then, these weights are incorporated into the original patch-level reconstruction objective. Let $\varepsilon_{i,j,\ell}^{t}$ denote the reconstruction error of patch $\ell$, and let $\mathcal{H}_{i,j}^{t}$ denote the masked patch set generated by PGM. The weighted local objective is defined as
\begin{equation}
\small
\mathcal{L}_{\mathrm{ARW}}^{(i,t)}
=
\frac{
\sum_{j}
\sum_{\ell\in\mathcal{H}_{i,j}^{t}}
\nu_{i,j,\ell}^{t}
\varepsilon_{i,j,\ell}^{t}
}{
\sum_{j}
\sum_{\ell\in\mathcal{H}_{i,j}^{t}}
\nu_{i,j,\ell}^{t}
}.
\end{equation}
Here, the numerator emphasizes reconstruction errors from patches with higher prototype-conditioned priorities, while normalization by the total weight prevents simply scaling up the overall loss. The prototype-conditioned attention and weighting head are jointly optimized through the reconstruction objective, rather than assigning weights solely based on patch reconstruction errors. ARW therefore adjusts the emphasis across masked patches while preserving their contributions to local learning. This complements PGM, and together they address two sources of masking inconsistency under non-IID data: PGM promotes consistency in the semantic regions selected as reconstruction targets, whereas ARW aligns the optimization emphasis assigned to them. By coordinating target selection and reconstruction priority through shared global prototypes, FedProtoMask encourages more compatible local updates before model aggregation.

\begin{table*}[t]
\centering
\small
\setlength{\tabcolsep}{5.5pt}
\begin{tabular}{llccccc}
\toprule
\multirow{2}{*}{Method}
& \multirow{2}{*}{Backbone}
& \multicolumn{2}{c}{CIFAR-10}
& \multicolumn{2}{c}{CIFAR-100}
& ImageNet \\
\cmidrule(lr){3-4}
\cmidrule(lr){5-6}
\cmidrule(lr){7-7}
&
& FT (10\%) & FT (100\%)
& FT (10\%) & FT (100\%)
& FT (10\%) \\
\midrule

Federated MAE
& Tiny-ViT
& 46.90 & 78.19 & 17.44 & 53.18 & 30.79 \\
Federated MAE + FedProtoMask
& Tiny-ViT
& \textbf{51.65} & \textbf{80.16}
& \textbf{21.03} & \textbf{56.45}
& \textbf{31.00} \\

\midrule
Federated SimMIM 
& Tiny-ViT
& 47.63 & 78.19 & 17.31 & 54.78 & 29.67 \\
Federated SimMIM + FedProtoMask
& Tiny-ViT
& \textbf{48.19} & \textbf{78.97}
& \textbf{17.86} & \textbf{55.08}
& \textbf{30.91} \\
\midrule

Federated MaskFeat
& Tiny-ViT
& 43.45 & 77.73 & 14.97 & 52.50 & 29.37 \\
Federated MaskFeat + FedProtoMask
& Tiny-ViT
& \textbf{47.18} & \textbf{79.43}
& \textbf{17.64} & \textbf{54.89}
& \textbf{30.58} \\
\midrule

Federated BEiT
& Tiny-ViT
& 47.71 & 78.50 & 17.37 & 54.59 & 29.61 \\
Federated BEiT + FedProtoMask
& Tiny-ViT
& \textbf{52.43} & \textbf{79.73}
& \textbf{20.85} & \textbf{55.12}
& \textbf{30.87} \\
\midrule

Federated DTM
& Tiny-ViT
& 47.22 & 77.83 & 17.27 & 54.39 & 30.84 \\
Federated DTM + FedProtoMask
& Tiny-ViT
& \textbf{51.20} & \textbf{79.16}
& \textbf{19.70} & \textbf{54.72}
& \textbf{31.32} \\

\midrule
FedMAR
& Tiny-ViT
& 46.90 & 78.91 & 17.44 & 54.29 & 30.44 \\
FedMAR + FedProtoMask
& Tiny-ViT
& \textbf{53.51} & \textbf{80.16}
& \textbf{20.37} & \textbf{55.20}
& \textbf{31.07} \\

\bottomrule
\end{tabular}
\caption{\textbf{Integration of FedProtoMask with different federated MIM baselines.} We report the average fine-tuning performance (\%) over three independent runs. Bold values indicate improvements obtained by integrating FedProtoMask.}
\label{tab:integration}
\end{table*}

\section{Experiments}


\subsection{Experimental Setup}

\textbf{Datasets and Federated Setup.} 
We perform federated MIM pre-training using Mini-ImageNet \cite{vinyals2016matching}, which is a subset sampled from ImageNet \cite{deng2009imagenet}. To simulate data heterogeneity across clients, its training set is partitioned according to class priors drawn from a Dirichlet distribution \cite{hsu2019measuring}. A smaller Dirichlet parameter $\alpha_{\mathrm{dir}}$ induces stronger skew level and we set $\alpha_{\mathrm{dir}} = 0.1$ by default for building severe heterogenity. Following the classical FedAvg framework \cite{mcmahan2017communication}, we consider an FL setting with 100 clients. In each communication round, 5 clients are randomly selected to conduct local training and upload their updated models to the server for aggregation. After pre-training, the aggregated global backbone is fine-tuned on CIFAR-10, CIFAR-100 \cite{krizhevsky2009learning}, and ImageNet, with Top-1 classification accuracy (\%) reported for evaluation.

\noindent\textbf{Implementation Details.}
For our experiments, FedProtoMask is implemented within both ViT-\cite{dosovitskiy2020image} and ResNet-based \cite{he2016deep} MIM frameworks to evaluate plug-and-play compatibility and facilitate comparisons with existing CNN-based federated SSL methods. In each case, the underlying MIM architecture and standard federated training pipeline remain unchanged, while PGM and ARW are introduced only for mask generation and reconstruction weighting, respectively. Unless otherwise specified, we use the masking ratio $p_{\mathrm{mask}}=0.75$, maintain $Q=30$ prototypes at each patch position, and perform 10 iterations of local prototype refinement. The initial prototype-guidance coefficient is set to $\alpha_0=0.5$, while the attention dimension of ARW is set to 64. For pre-training, we adopt AdamW \cite{loshchilov2019decoupled} with a batch size of 128, a base learning rate of $1.5\times10^{-4}$, and a weight decay of $0.05$. All experiments are implemented in PyTorch. Complete training configurations are provided in the appendix.

\begin{table}[t]
\centering
\scriptsize
\setlength{\tabcolsep}{2.3pt}
\begin{tabular}{lccccc}
\toprule
Method & Backbone & Params & CIFAR-10 & CIFAR-100 & ImageNet \\
\midrule
FedU
& ResNet-18 & 38.47M & $71.76\pm0.14$ & $38.21\pm0.38$ & $64.86\pm0.65$ \\
FedEMA
& ResNet-18 & 38.47M & $70.49\pm0.52$ & $40.52\pm0.21$ & $65.01\pm0.47$ \\
Orchestra
& ResNet-18 & 11.84M & $88.61\pm0.68$ & $69.87\pm0.59$ & $64.79\pm0.33$ \\
FeatARC
& ResNet-18 & 11.70M & $89.35\pm0.27$  & $63.88\pm0.12$ & $\underline{67.72}\pm0.25$ \\
LDAWA
& ResNet-18 & 15.39M & $89.71\pm0.45$ & $68.72\pm0.43$ & $51.18\pm0.58$ \\
FedU$^2$
& ResNet-18 & 15.39M & $82.08\pm0.19$ & $55.17\pm0.36$ & $45.01\pm0.24$ \\
FedGaLA
& ResNet-18 & 12.03M & $91.42\pm0.42$ & $68.59\pm0.11$ & $65.15\pm0.49$ \\
FedMAR
& ResNet-18 & 22.50M & $\underline{92.42}\pm0.28$ & $\underline{70.62}\pm0.17$ & $65.51\pm0.29$ \\
\midrule
Ours
& ResNet-18 & 11.94M
& $\mathbf{92.67}\pm0.31$ & $\mathbf{72.31}\pm0.35$ & $\mathbf{67.90}\pm0.19$ \\
\bottomrule
\end{tabular}
\caption{\textbf{Comparison with state-of-the-art federated SSL methods.} Results show the average performance (\%) $\pm$ standard deviation over three trials. The best and second-best results are highlighted in bold and underlined, respectively.}
\label{tab:sota}
\end{table}

\begin{table}[t]
\centering
\small
\setlength{\tabcolsep}{5pt}
\renewcommand{\arraystretch}{0.95}
\begin{tabular}{ccccc}
\toprule
Base Method & PGM & ARW & CIFAR-10 & CIFAR-100 \\
\midrule
Federated MAE &            &            & 78.19 & 53.18 \\
Federated MAE & \checkmark &            & 78.48 & 53.66 \\
Federated MAE &            & \checkmark & 78.99 & 55.20 \\
Federated MAE & \checkmark & \checkmark
       & \textbf{80.16} & \textbf{56.45} \\
\bottomrule
\end{tabular}
\caption{\textbf{Effectiveness of the two core components.} Results are averaged over three independent runs.}
\label{tab:ablation}
\end{table}

\subsection{Experimental Results}

\noindent\textbf{Plug-and-Play Compatibility for Federated MIM.}
We first evaluate whether FedProtoMask can be readily incorporated into various federated MIM methods for better representation learning. To provide a broad evaluation, we consider both classical and recent representative MIM approaches, including MAE \cite{he2022masked}, SimMIM \cite{xie2022simmim}, MaskFeat \cite{wei2022masked}, BEiT \cite{bao2021beit}, and DTM \cite{kim2025morphing}, and implement their federated counterparts under the same FedAvg setting. We additionally include FedMAR \cite{chen2026understanding}, a recent heterogeneity-aware federated MIM method. For each baseline, we use the same Tiny-ViT backbone and compare its original implementation with the corresponding version equipped with FedProtoMask. All methods are pre-trained for 100 communication rounds and fine-tuned for 50 epochs. As shown in Table~\ref{tab:integration}, we find that FedProtoMask can consistently improve fine-tuning performance across all evaluated baselines and downstream datasets. The improvements are particularly evident on CIFAR-100, where low-resolution images and a large number of classes make representation transfer more challenging. Moreover, the consistent effectiveness across diverse baselines also demonstrates the broad compatibility of FedProtoMask, which requires only minor modifications to mask selection and reconstruction weighting.

\noindent\textbf{Comparison with State-of-the-art Federated SSL.} 
Beyond plug-and-play evaluation, we compare FedProtoMask with state-of-the-art federated SSL approaches to assess its overall competitiveness. The comparison includes FedU \cite{zhuang2021collaborative}, FedEMA \cite{zhuang2021divergence}, Orchestra \cite{lubana2022orchestra}, FeatARC \cite{wang2022does}, LDAWA \cite{rehman2023dawa}, FedU$^2$ \cite{liao2024rethinking}, FedGaLA \cite{pourpanah2025federated}, and FedMAR under the same non-IID partition and downstream fine-tuning protocol. Since many methods were originally developed for CNN-based pre-training, we use ResNet-18 as the backbone for consistent comparison. For a stronger evaluation of representation quality, all methods are pre-trained for 200 communication rounds and fine-tuned for 100 epochs. Table 2 shows that FedProtoMask achieves the best fine-tuning performance across CIFAR-10, CIFAR-100, and ImageNet. Moreover, FedProtoMask contains only 11.94M parameters, indicating limited additional model overhead. These results show that FedProtoMask achieves strong representation quality while maintaining an acceptable model size.

\noindent\textbf{Ablation Study on PGM and ARW.} PGM and ARW constitute the two core modules of FedProtoMask, and we therefore would like to examine their respective contributions to its performance. Using federated MAE as the base method, we construct three variants by enabling PGM only, ARW only, or both components, while keeping the remaining training settings unchanged. These variants are then pre-trained for 100 communication rounds and fine-tuned for 50 epochs. As demonstrated in Table~\ref{tab:ablation}, either component alone improves downstream fine-tuning performance, indicating that both prototype-guided mask selection and adaptive loss weighting are beneficial to federated MIM. ARW produces a particularly noticeable gain on CIFAR-100, whereas the complete configuration achieves the highest performance on both datasets. These findings reveal the complementary roles of the two components: PGM coordinates which patches are selected as reconstruction targets, while ARW adjusts the optimization emphasis assigned to those selected patches.

\section{Conclusion}

This paper reveals that masking policy plays an important role in controlling cross-client representation consistency in federated MIM. Our analysis shows that policy-induced masking deviation determines the worst-case semantic representability guarantee and that deviation-aware guided masking achieves a more favorable bound than random masking. Based on these findings, we propose FedProtoMask, a plug-and-play add-on that realizes deviation-aware masking through PGM and adjusts patch-level optimization priorities through ARW. Extensive experiments demonstrate its effectiveness, compatibility with existing federated MIM methods, and robustness across heterogeneous settings, while ablations verify the complementary roles of PGM and ARW. These results highlight that masking policy, traditionally viewed as a fixed preprocessing operation in MIM, is a crucial design dimension for developing more robust federated representation learning methods under heterogeneous data.

\bibliography{aaai2027}

\clearpage
\onecolumn

\begin{center}
    {\LARGE\bfseries Appendix}
\end{center}

\vspace{0.5cm}

\appendix
\setcounter{secnumdepth}{1}

\section{Full Pseudocode of FedProtoMask}
\label{sec_pseudocode}

\begin{algorithm}[h!]
\caption{Training Procedure of FedProtoMask}
\label{alg_fedprotomask}
\begin{algorithmic}[1]

\REQUIRE Initial model $W^0$, communication rounds $T$, local updates $E$, learning rate $\eta$, masking ratio $p_{\mathrm{mask}}$, number of prototypes $Q$
\ENSURE Optimized global model $W^T$

\FOR{$t=0,\ldots,T-1$}

    \STATE Server selects participating clients $\mathcal{S}_t$

    \STATE Server broadcasts $W^t$ and global prototypes $G^t$ to $\mathcal{S}_t$

    \FOR{client $i\in\mathcal{S}_t$ in parallel}

        \STATE Extract patch representations $h_{i,j,\ell}^{t}$ using $W^t$

        \STATE Initialize local prototypes:
        \[
        \widetilde{p}_{i,q,\ell}^{t}
        =
        \begin{cases}
        \text{local patch representations}, & t=0,\\
        g_{q,\ell}^{t}, & t>0
        \end{cases}
        \]

        \STATE Refine local prototypes by nearest-center assignment and centroid updating (Eq.(12))

        \STATE Upload local prototypes $p_i^t$ and sample number $n_i^t$ to server

    \ENDFOR

    \STATE Server aggregates global prototypes:
    \begin{equation}
    \begin{aligned}
        &g_{q,\ell}^{t}
        =
        \frac{
        \sum_{i\in\mathcal{S}_{t}}
        n_{i}^{t}p_{i,q,\ell}^{t}
        }{
        \sum_{i\in\mathcal{S}_{t}}
        n_{i}^{t}
        }, \quad G^t
        =
        \{g_{q,\ell}^{t}\}_{q=1,\ell=1}^{Q,L}
    \end{aligned}
    \end{equation}

    \STATE Server broadcasts updated $G^t$ to $\mathcal{S}_t$

    \FOR{client $i\in\mathcal{S}_t$ in parallel}

        \STATE Compute prototype-guided masking scores $s_{i,j,\ell}^{t}=\sigma
        \left(
        \operatorname{Norm}
        \left[
        -\min_{q\in[Q]}
        \operatorname{dist}
        \left(
        h_{i,j,\ell}^{t},
        g_{q,\ell}^{t}
        \right)
        \right]
        \right),$ 

        \STATE Generate stochastic masking criteria:
        \[
        \tilde{s}_{i,j,\ell}^{t}
        =
        (1-\alpha_t)u_{i,j,\ell}^{t}
        +
        \alpha_t s_{i,j,\ell}^{t}
        \]

        \STATE Select visible and masked patches according to $p_{\mathrm{mask}}$ and $\tilde{s}_{i,j,\ell}^{t}$

        \STATE Construct prototype conditioned context $\mathbf{o}_{i,j,\ell}^{t}$ through attention (Eq.(17))

        \STATE Compute reconstruction weights $\nu_{i,j,\ell}^{t}$ using $\mathbf{o}_{i,j,\ell}^{t}$ (Eq.(18))

        \STATE Define the weighted local objective:
        \begin{equation}
        \mathcal{L}_{\mathrm{ARW}}^{(i,t)}
        =
        \frac{
        \sum_{j}
        \sum_{\ell\in\mathcal{H}_{i,j}^{t}}
        \nu_{i,j,\ell}^{t}
        \varepsilon_{i,j,\ell}^{t}
        }{
        \sum_{j}
        \sum_{\ell\in\mathcal{H}_{i,j}^{t}}
        \nu_{i,j,\ell}^{t}
        }.
        \end{equation}

        \STATE Update local model $        W_{i,E}^{t}
        \leftarrow
        SGD
        (
        W^t,\eta,E,
        \mathcal{L}_{\mathrm{ARW}}^{(i,t)}
        )$

        \STATE Upload $W_{i,E}^{t}$ to server

    \ENDFOR

    \STATE Server aggregates local models $    W^{t+1}
    =
    \frac{1}{|\mathcal{S}_t|}
    \sum_{i\in\mathcal{S}_t}
    W_{i,E}^{t}$
\ENDFOR

\end{algorithmic}
\end{algorithm}

\newpage
\section{Details for Experiment Setup}
\label{sec_appendix_setup}

To facilitate reproducibility, we provide detailed experimental configurations and running environments in this section. Table~\ref{tab1} summarizes the model architectures, datasets, training hyperparameters, federated learning settings, and FedProtoMask-specific parameters used throughout the experiments. In particular, we report the key settings for prototype construction and guidance scheduling to clarify the implementation details of the proposed framework. Table~\ref{tab2} further provides the hardware and software configurations used for all experiments.

\begin{table}[h!]
\centering
\begin{tabular}{l c} \hline
 & Details \\
\hline
Model Architecture & ResNet / Vision Transformer (ViT) \\
Number of layers in ResNet & 18 \\
Number of blocks in ViT & Encoder 9, Decoder 5 (Tiny Setup) \\
Pre-train Dataset & Mini-ImageNet \\
Fine-tune Dataset & CIFAR-10/100, ImageNet \\
Non-IID Options (i.e. the value of $\alpha$) & $\{1, 0.1 (\text{default}), 0.01\}$\\
Fine-tuning Epochs & 50/100 (for 100/200 pretraining rounds)\\ 
Pre-train Batch Size & 128 \\
Fine-tune Batch Size & 512 (CIFAR-10/100), 1024 (ImageNet) \\
Base Learning Rate & 1.5e-4\\
Random Seeds & $0, 10, 100$ \\
\hline
\textbf{For Federated Learning (FL):} & \\
Number of clients & $100$ \\
Number of sampled clients per round & $5$ \\
Number of local training epochs & $5$ \\
Number of total training rounds & $100/200$ \\
\hline
\textbf{For FedProtoMask:} & \\
Number of Prototypes per Patch Position & 30 \\
Local Prototype Refinement Iterations & 10 \\
Attention Dimension in ARW & 64 \\
Mask ratio & 0.75 \\
Initial Guidance Strength $\alpha_0$ & 0.5 \\
Guidance Schedule & Cosine decay \\
\hline
\end{tabular}
\caption{Settings of Experiments.}
\label{tab1}
\end{table}

\begin{table}[h!]
\centering
\vskip 0.15in
\begin{tabular}{l c} \hline
Config & Details \\ [0.5ex] 
 \hline
 Server GPU Count & 2 \\
 Server GPU Type &  NVIDIA RTX A5000 (24GB) \\ 
 Server CPU Type & AMD Ryzen Threadripper PRO 3945WX 12-Cores \\
 CUDA & 13.0 \\
 Framework & PyTorch \\ \hline
\end{tabular}
\caption{Settings of Running Environment.}
\label{tab2}
\end{table}

\newpage

\section{Further Experiments}
\label{sec_further_exp}

\subsection{Representation Visualization and Model Consistency Analysis}

While the downstream performance improvements validate the effectiveness of FedProtoMask, they do not directly reveal how the proposed masking strategy influences the consistency of learned representations across heterogeneous clients. To further investigate it, we analyze whether FedProtoMask can reduce cross-client inconsistency from both qualitative and quantitative perspectives.

\begin{figure}[t!]
\centering
\includegraphics[width=\linewidth]{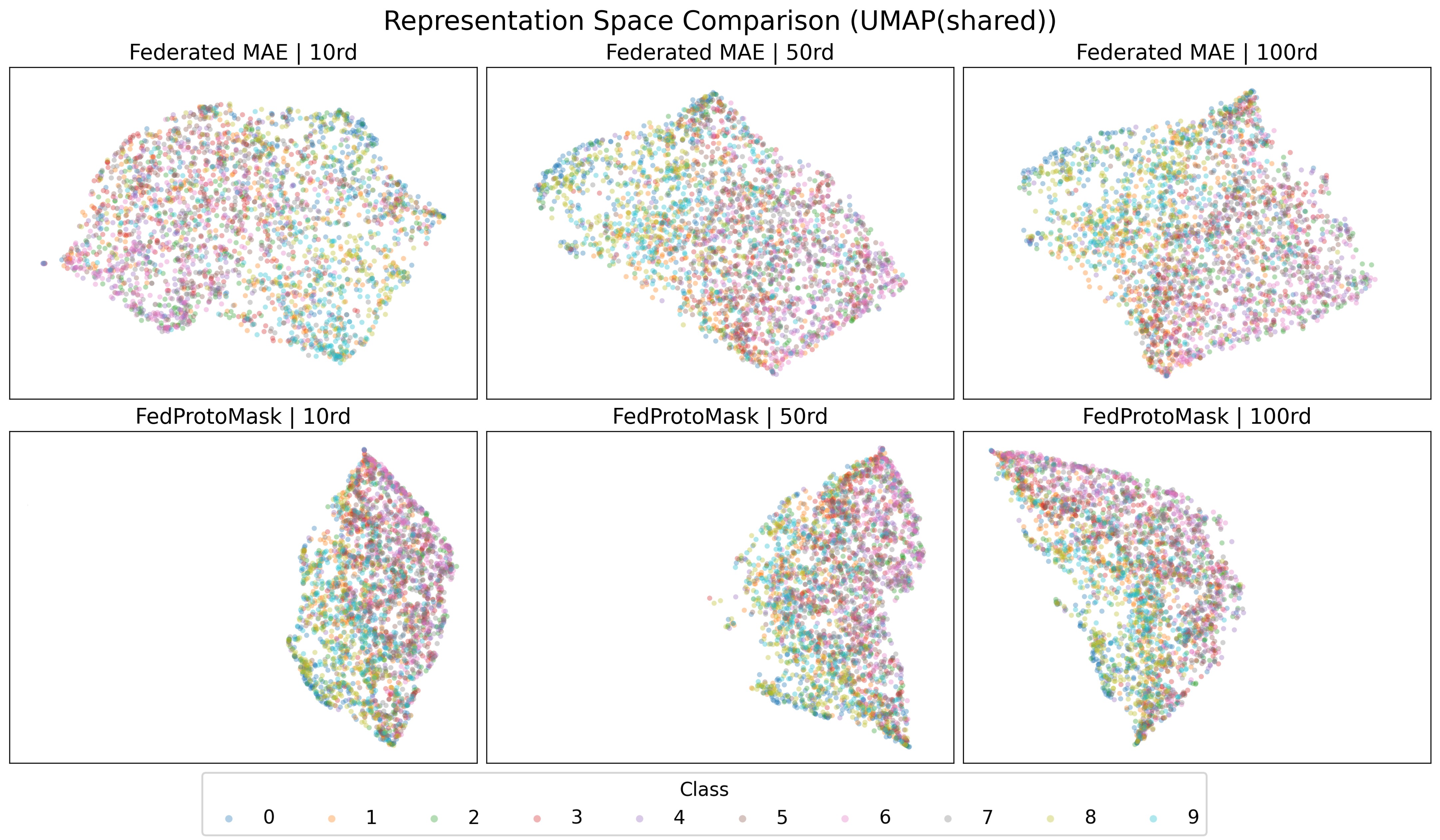}
\caption{
\textbf{Visualization of representation space evolution during federated training.} UMAP projections of learned representations from Federated MAE and FedProtoMask at different communication rounds. 
}
\label{fig:representation_visualization}
\end{figure}

\noindent\textbf{Visualization of Representation Evolution.} For the qualitative evaluation, we try to visualize the representation evolution of Federated MAE \cite{he2022masked} and FedProtoMask during federated training. Following common practices in representation analysis \cite{wang2022does, chen2026understanding}, we apply dimensionality reduction before visualization and project learned features into a two-dimensional embedding space for qualitative comparison. Specifically, we extract encoder representations from ViT backbones at different communication rounds (10, 50, and 100 rounds). The patch-level representations are aggregated into sample-level features and normalized before visualization. To ensure a fair comparison across different models and training stages, representations from all checkpoints are first projected into a shared PCA space and then mapped into a common two-dimensional UMAP space. Figure~\ref{fig:representation_visualization} presents the resulting representation evolution. Compared with Federated MAE, FedProtoMask maintains a more compact and stable representation structure throughout training. As communication progresses, the representation space learned by FedProtoMask exhibits more consistent semantic organization, whereas Federated MAE shows larger variations across different training stages. This observation indicates that coordinating masking decisions through shared semantic prototypes helps reduce the representation inconsistency introduced by independently sampled masks, leading to more stable federated representation learning under heterogeneous client data.

\noindent\textbf{Quantitative Consistency Analysis.}
While the visualization provides an intuitive qualitative comparison, the projected embedding space alone cannot fully quantify the consistency among different client models. To provide a quantitative assessment, we measure cross-client divergence from both optimization and representation perspectives. Specifically, we compute the $\ell_2$ distance of model parameters to evaluate the alignment of local updates, and measure representation distances to characterize the consistency of learned semantic spaces. For model-level consistency, we compare the divergence among the federated global model and two local models trained solely on data from client 1 and client 100, respectively. As summarized in Table~\ref{tab:model_parameter_distance}, FedProtoMask consistently achieves substantially smaller parameter distances than Federated MAE across all comparison pairs. In particular, the reduced distance between different local models indicates that FedProtoMask encourages more compatible optimization directions across non-IID clients before aggregation, alleviating the update divergence caused by non-IID data.

Beyond parameter-level alignment, representation consistency provides a more direct measure of whether different clients learn compatible semantic structures. Table~\ref{tab:representation_distance} reports the representation distances between the corresponding local and global models. FedProtoMask achieves significantly lower representation distances than Federated MAE under all comparison settings, demonstrating that the learned feature spaces remain more aligned across heterogeneous clients. Together with the visualization results, these quantitative analyses show that coordinating masking decisions through shared semantic prototypes reduces cross-client inconsistency at both the optimization and representation levels, supporting the effectiveness of FedProtoMask for robust federated representation learning.

\begin{table}[h!]
\centering
\begin{tabular}{l c c c}
\hline
Model Parameter Difference 
& Local 1 vs Global 
& Local 1 vs Local 100 
& Local 100 vs Global \\
\hline

Federated MAE 
& 13.36 
& 16.27 
& 13.66 \\

FedProtoMask
& \textbf{4.23}
& \textbf{4.85}
& \textbf{4.32} \\

\hline
\end{tabular}
\caption{\textbf{Model parameter consistency comparison between Federated MAE and FedProtoMask.} The table reports the mean $l_2$ distance of three runs.}
\label{tab:model_parameter_distance}
\end{table}

\begin{table}[h!]
\centering
\begin{tabular}{l c c c}
\hline
Representation Distance 
& Local 1 vs Global 
& Local 1 vs Local 100 
& Local 100 vs Global \\
\hline

Federated MAE 
& 42.50 
& 46.75 
& 40.59 \\

FedProtoMask
& \textbf{16.95}
& \textbf{19.98}
& \textbf{16.68} \\

\hline
\end{tabular}
\caption{\textbf{Representation consistency comparison between Federated MAE and FedProtoMask.} We show the average $l_2$ distance over threen trials.}
\label{tab:representation_distance}
\end{table}

\subsection{Component Analysis of PGM Strategy}

To better understand the design principles behind PGM, we analyze how its key masking strategy affects representation learning under heterogeneous federated training. Specifically, PGM first constructs globally shared semantic prototypes through the statistics pass and then uses these prototypes to guide local mask selection during the training pass. Therefore, the effectiveness of PGM depends on how prototype guidance is incorporated into the masking process: insufficient guidance may fail to reduce the inconsistency caused by independently sampled masks, whereas excessive guidance may limit the stochastic diversity required for effective exploration. We investigate these design choices from two aspects: the initial guidance strength $\alpha_0$ and the formulation of the masking score.

\noindent\textbf{Effect of Guidance Strength.}
The initial guidance strength $\alpha_0$ controls the contribution of prototype-based semantic guidance when combining the guided score with random noise. Specifically, a larger $\alpha_0$ encourages mask selection to rely more on shared prototype information, while a smaller value preserves more randomness in the masking process. Since PGM aims to balance semantic consistency and stochastic exploration, we evaluate different choices of $\alpha_0$ while keeping all other training configurations unchanged. The results about this experiment are reported below. As shown in Table~\ref{tab:alpha_sensitivity}, $\alpha_0=0.5$ achieves the best performance on both CIFAR-10 and CIFAR-100. When $\alpha_0=0.1$, the limited prototype guidance provides insufficient semantic coordination, resulting in smaller improvements. In contrast, setting $\alpha_0=1.0$ fully relies on prototype-guided scores at the beginning of training, but slightly degrades performance due to reduced stochastic exploration. These observations suggest that PGM benefits from a mixed guidance strategy rather than completely relying on either random or guided masking. A moderate initial guidance strength allows the model to exploit shared semantic structures to alleviate cross-client inconsistency while maintaining sufficient diversity for exploration. Moreover, since the guidance coefficient gradually decays during training, later stages naturally shift toward more stochastic exploration. This behavior is desirable in federated optimization, where repeated communication rounds gradually incorporate shared semantic information and provide opportunities to discover complementary patterns beyond the initially aligned regions.

\begin{table}[h!]
\centering
\begin{tabular}{c c c}
\hline
Initial Guidance Strength  & CIFAR-10 & CIFAR-100 \\
\hline
$\alpha_0 = 1.0$ & 79.15 & 55.94 \\
$\alpha_0 = 0.5$ & \textbf{80.16} & \textbf{56.45} \\
$\alpha_0 = 0.1$ & 79.50 & 55.82 \\
\hline
\end{tabular}
\caption{\textbf{Effect of different initial guidance strengths $\alpha_0$ in PGM.} The table reports the mean performance over three trials.}
\label{tab:alpha_sensitivity}
\end{table}

\noindent\textbf{Effect of Guided Score Formulation.}
After studying the impact of the initial guidance strength $\alpha_0$, we further investigate different score construction strategies to understand how prototype guidance and stochastic exploration should be combined in PGM. While the previous experiment adjusts the amount of guidance under a fixed masking formulation, this analysis examines the masking policy itself by comparing four different score designs: random score only, guided score only, constant random-guided mixing, and the proposed cosine-scheduled mixing strategy. All variants are evaluated under the same training configurations, and the results averaged over three independent runs are summarized in Table~\ref{tab:pgm_score_ablation}.

The comparison reveals several important observations. Using the guided score alone already improves over random masking, demonstrating the benefit of incorporating shared semantic information into mask selection. However, it does not achieve the best performance, suggesting that removing stochastic exploration may limit the diversity of reconstruction targets. Combining random and guided scores with a fixed mixing strategy further improves the results, indicating that both semantic coordination and randomness contribute to effective federated MIM. Among all variants, the cosine-scheduled mixing strategy achieves the highest performance on both CIFAR-10 and CIFAR-100. This improvement suggests that the balance between guidance and exploration should evolve throughout training: stronger semantic guidance is beneficial at earlier stages to alleviate cross-client inconsistency, while gradually increasing exploration in later stages allows the model to discover complementary semantic patterns after local representations become better aligned. These findings support the design principle of PGM that effective federated masking should dynamically balance exploitation of shared semantic structures and exploration of diverse visual information rather than relying exclusively on either strategy.

\begin{table}[h!]
\centering
\begin{tabular}{l c c}
\hline
Score Formulation & CIFAR-10 & CIFAR-100 \\
\hline
Random Score Only 
& 78.19 & 53.18 \\
Guided Score Only 
& 79.35 & 56.24 \\
Constant Random + Cosine-scheduled Guided 
& 79.60 & 55.77 \\
\hline
Cosine-scheduled Mixing (Ours)
& \textbf{80.16} & \textbf{56.45} \\
\hline
\end{tabular}
\caption{\textbf{Ablation study of masking score formulations in PGM.} The results are averaged over three independent runs.}
\label{tab:pgm_score_ablation}
\end{table}

\subsection{Robustness Study under Diverse Heterogeneous Distributions}

Since FedProtoMask is designed to mitigate representation inconsistency caused by non-IID client data, we then evaluate its robustness under diverse forms and levels of heterogeneity. While the main experiments consider a fixed non-IID setting, client distributions in practical federated environments can vary substantially in both semantic composition and feature characteristics. Therefore, we investigate two representative sources of heterogeneity: label distribution shift controlled by Dirichlet partitioning and feature-level distribution shifts. These experiments aim to examine whether the benefit of coordinated masking remains stable beyond a single heterogeneous setting.

\noindent\textbf{Robustness over Label-skew Heterogenity.}
We first investigate the robustness of FedProtoMask under different levels of label distribution shift. Specifically, we vary the Dirichlet concentration parameter $\alpha_{\mathrm{dir}}$ to control the degree of label heterogeneity, where larger values correspond to more balanced client distributions and smaller values indicate stronger non-IID conditions. The results are reported in Table~\ref{tab:dirichlet_robustness}. FedProtoMask consistently improves over Federated MAE across all evaluated settings, with the performance gains remaining evident under severe label skew ($\alpha_{\mathrm{dir}}=0.01$). This observation aligns with our theoretical analysis that independently sampled masking policies may introduce additional deviation when client semantics differ substantially, whereas coordinated masking can alleviate such inconsistency. Moreover, the stable improvements across different levels of label heterogeneity demonstrate that FedProtoMask is not limited to a specific distribution scenario and can effectively enhance federated MIM under varying degrees of client imbalance.

\begin{table}[t!]
\centering
\resizebox{0.99\linewidth}{!}{%
\begin{tabular}{l c c c | c c c}
\hline
& \multicolumn{3}{c}{CIFAR-10} 
& \multicolumn{3}{c}{CIFAR-100} \\
\cline{2-7}
Method 
& $\alpha_{\mathrm{dir}}=1.0$ 
& $\alpha_{\mathrm{dir}}=0.1$ 
& $\alpha_{\mathrm{dir}}=0.01$
& $\alpha_{\mathrm{dir}}=1.0$ 
& $\alpha_{\mathrm{dir}}=0.1$ 
& $\alpha_{\mathrm{dir}}=0.01$ \\
\hline
Federated MAE 
& 79.15 & 78.19 & 78.45
& 56.14 & 53.18 & 53.30 \\

Federated MAE + FedProtoMask
& \textbf{79.63} & \textbf{80.16} & \textbf{79.30}
& \textbf{56.45} & \textbf{56.45} & \textbf{56.03} \\
\hline
\end{tabular}}
\caption{\textbf{Evaulation of FedProtoMask under different levels of label heterogeneity.} We report the average performance collected from three trials.}
\label{tab:dirichlet_robustness}
\end{table}

\begin{table}[h!]
\centering
\begin{tabular}{l c c}
\hline
Method & CIFAR-10 & CIFAR-100 \\
\hline
Federated MAE 
& 78.87 & 56.06 \\

Federated MAE + FedProtoMask 
& \textbf{79.64} & \textbf{56.25} \\
\hline
Federated SimMIM 
& 78.40 & 55.03 \\

Federated SimMIM + FedProtoMask 
& \textbf{78.77} & \textbf{55.79} \\
\hline
Federated BEiT 
& 79.08 & 55.52 \\

Federated BEiT + FedProtoMask 
& \textbf{79.47} & \textbf{56.76} \\
\hline
\end{tabular}
\caption{\textbf{Evaulation of FedProtoMask under feature-level non-IID distribution.} The table shows the average results computed from three independent runs.}
\label{tab:feature_noniid}
\end{table}

\begin{table}[h!]
\centering
\begin{tabular}{lcc}
\toprule
\textbf{Method} &
\textbf{CIFAR-10} &
\textbf{CIFAR-100} \\
\midrule
Federated MAE (Random Masking)
& 78.19 & 53.18 \\
Federated MAE + AMT
& 78.23 & 54.04 \\
Federated MAE + SBM
& 79.30 & 55.67 \\
Federated MAE + FedProtoMask
& \textbf{80.16} & \textbf{56.45} \\
\bottomrule
\end{tabular}
\caption{\textbf{Comparison with informed-masking strategies under federated MIM.}
Top-1 fine-tuning accuracy (\%) on CIFAR-10 and CIFAR-100. AMT and the SBM component of SBAM are adapted to the same federated MAE framework with a fixed masking ratio of $75\%$.}
\label{tab:informed_masking}
\end{table}

\noindent\textbf{Effect of Feature Distribution Shift.}
Beyond label distribution shift, we next investigate whether FedProtoMask remains effective under feature-level heterogeneity, where clients observe different visual domains despite sharing the same label space. Following previous federated learning studies \cite{wang2022does,zhu2021federated, chen2026understanding}, we simulate feature heterogeneity by uniformly dividing the dataset across clients and applying client-specific data augmentations before training. In this setting, the local labels remain unchanged, while the input features are transformed into different domains, introducing distribution shifts across clients. We evaluate FedProtoMask on several representative federated MIM baselines discussed in the main experiments, including Federated MAE \cite{he2022masked}, Federated SimMIM \cite{xie2022simmim}, and Federated BEiT \cite{bao2021beit}, to examine whether the proposed masking strategy can generalize across different reconstruction paradigms. Table~\ref{tab:feature_noniid} summarizes the comparison results. FedProtoMask consistently improves all evaluated federated MIM frameworks, demonstrating that its effectiveness is not tied to a specific architecture or reconstruction objective. More importantly, the consistent gains under feature-level distribution shifts indicate that coordinating masking decisions through shared semantic prototypes remains beneficial even when client discrepancies arise from visual domain variation rather than label imbalance. Although our theoretical analysis focuses on a representative heterogeneous setting, these results suggest that the principle of reducing masking-induced representation inconsistency can extend to broader forms of federated heterogeneity.

\subsection{Comparison with Informed-Masking Strategies}
\label{sec:informed_masking}

The main experiments demonstrate that FedProtoMask consistently improves existing federated MIM frameworks and achieves competitive performance against state-of-the-art federated SSL methods. The preceding component analysis further validates the effectiveness of prototype guidance and stochastic exploration in PGM. However, these comparisons do not directly examine how FedProtoMask performs against existing informed-masking strategies. To provide a more targeted evaluation, we additionally compare FedProtoMask with representative masking methods originally developed for centralized MIM, after adapting them to the same federated setting.

Specifically, we consider Attention-driven Masking and Throwing (AMT)~\cite{liu2023amt}, which exploits self-attention information to guide mask selection, and Salience-Based Masking (SBM), a component of Salience-Based Adaptive Masking (SBAM)~\cite{choi2024sbam} that prioritizes salient image tokens during masking. Since the original SBAM framework additionally incorporates an adaptive masking ratio, we adopt its SBM component to maintain a fixed masking ratio across methods. All compared strategies are implemented within the same federated MAE framework, using identical data partitions, backbone architecture, and pre-training and fine-tuning protocols. In particular, all methods use a masking ratio of $75\%$, ensuring that performance differences are evaluated under consistent masking budgets. The comparison results are presented in Table~\ref{tab:informed_masking}.

As shown in Table~\ref{tab:informed_masking}, both AMT and SBM improve upon conventional random masking in federated MAE, indicating that informative mask selection can also benefit representation learning under heterogeneous client data. Nevertheless, FedProtoMask achieves the highest fine-tuning accuracy on both CIFAR-10 and CIFAR-100. Compared with SBM, the stronger informed-masking baseline, FedProtoMask achieves additional improvements of 0.86 and 0.78 percentage points, respectively. These results suggest that incorporating patch-level importance into mask selection is beneficial, while coordinating masking decisions through shared global prototypes provides further advantages in heterogeneous federated environments. Together with the component analysis, this comparison supports the effectiveness of combining globally coordinated mask selection with adaptive reconstruction weighting in FedProtoMask.

\newpage

\section{Additional Discussions}

\subsection{Communication Overhead Analysis}

FedProtoMask is designed as a plug-and-play extension of existing federated MIM frameworks and preserves the original model aggregation procedure. In conventional federated training, each communication round involves uploading local model parameters from selected clients to the server and broadcasting the aggregated global model back to clients. FedProtoMask follows the same model update process and introduces additional communication only for Prototype-Guided Masking (PGM). During the statistics pass, participating clients upload their local prototypes to the server, where they are aggregated into global prototypes and subsequently broadcast back to clients for guiding mask generation in the training pass. Therefore, compared with standard federated MIM, FedProtoMask requires one additional client-to-server transmission and one additional server-to-client transmission for prototype synchronization. In contrast, Adaptive Reconstruction Weighting (ARW) directly reuses the global prototypes provided by PGM and does not introduce any additional communication cost.

The communication cost introduced by PGM is determined by the size of the global prototype set. Given $Q$ prototypes maintained for each of the $L$ patch positions with representation dimension $D$, the number of transmitted prototype values is
\begin{equation}
N_{\mathrm{proto}}
=
QLD .
\end{equation}
Accordingly, when each value is represented using $b$ bytes, the corresponding communication volume is
\begin{equation}
N'_{\mathrm{proto}}
=
bQLD .
\end{equation}
In our experiments, the ViT-Tiny backbone contains 9 encoder blocks and 5 decoder blocks with 11.6M parameters. The adopted prototype configuration uses $Q=30$, $L=196$, and $D=320$, resulting in
\begin{equation}
N_{\mathrm{proto}}
=
30\times196\times320
\approx
1.88\mathrm{M}
\end{equation}
prototype values. Under FP32 transmission, this introduces approximately 7.5MB additional communication, compared with about 46.4MB required for transmitting the model parameters. Although this represents an upper-bound estimation using full precision, prototypes serve as semantic reference points rather than trainable model weights and therefore do not require the same numerical precision as model updates. With FP16 transmission, the prototype communication is reduced to approximately 3.8MB, corresponding to only
\begin{equation}
\frac{3.8}{46.4}
\approx
8.1\%
\end{equation}
of the model communication.

The scalability of this additional cost is determined by the relationship between prototype size and backbone capacity. Unlike model parameters, whose size grows with the depth and width of the entire network, prototype communication is mainly controlled by the semantic granularity required for guidance, i.e., $Q$, $L$, and $D$. As a result, the relative communication cost becomes smaller when applying FedProtoMask to larger backbones. For example, under the same prototype configuration, a ViT-Base backbone with approximately 86M parameters requires around 9.0MB prototype transmission under FP16, while the corresponding model communication is approximately 344MB. The relative additional cost is therefore reduced to about
\begin{equation}
\frac{9.0}{344}
\approx
2.6\%.
\end{equation}
Moreover, the number of prototypes $Q$ provides an explicit trade-off between semantic granularity and communication efficiency, allowing FedProtoMask to adapt to different deployment constraints. Overall, FedProtoMask introduces a controllable communication increase while maintaining compatibility with existing federated MIM frameworks and providing additional semantic coordination across heterogeneous clients.

\subsection{Computational and Memory Cost Study}
\label{sec:computational_overhead}

We further evaluate the practical computational and memory overhead introduced by FedProtoMask. Compared with conventional Federated MAE, the additional operations mainly arise from prototype construction and refinement during the statistics pass, together with prototype-guided masking and adaptive reconstruction weighting during local training. Under the same experimental configuration, the average client-training time increases from 10.15 s to 12.97 s, while prototype construction requires approximately 5.72 s per participating client. In contrast, server-side prototype aggregation takes only 0.01 s per round, indicating negligible additional server computation. Moreover, the peak GPU memory usage during client training remains comparable, measuring 6.223 GiB for Federated MAE and 5.983 GiB for FedProtoMask. The separate statistics pass requires approximately 1.726 GiB of GPU memory. These measurements show that the additional computational cost is primarily associated with client-side prototype processing, while the proposed modules introduce no observed increase in peak client-training memory consumption. Overall, FedProtoMask maintains its compatibility with existing federated MIM frameworks while introducing additional computation for global semantic coordination.

\subsection{Privacy Considerations}

FedProtoMask follows the standard privacy principle of federated learning by keeping raw client data local throughout the training process. Similar to conventional federated MIM frameworks, clients never exchange original images, patch-level observations, or individual training samples with the server. The additional information introduced by FedProtoMask comes only from the prototype exchange required by Prototype-Guided Masking (PGM), where clients upload local prototypes and receive the aggregated global prototypes for guiding mask construction. Therefore, FedProtoMask does not change the fundamental data-sharing assumption of federated learning, where raw data remain inaccessible to other clients and the server.

The shared prototypes represent aggregated semantic information rather than individual client samples. Specifically, each prototype is obtained by aggregating multiple local patch representations through prototype updating, and therefore summarizes common semantic patterns observed in local data instead of preserving direct sample-level information. Unlike raw image patches or individual feature embeddings, these prototypes do not maintain an explicit correspondence to any single training example. As a result, prototype exchange enables semantic coordination among clients while avoiding direct exposure of local visual data.

Nevertheless, similar to model parameters exchanged in conventional federated learning, shared prototypes may still contain indirect statistical information about local data distributions. Therefore, FedProtoMask should be considered compatible with, rather than a replacement for, existing privacy-enhancing mechanisms. In scenarios requiring stronger privacy guarantees, prototype communication can be combined with established techniques such as secure aggregation \cite{so2023securing} or differential privacy \cite{wei2020federated} to further protect transmitted information. This design flexibility allows FedProtoMask to preserve its semantic coordination capability while adapting to different privacy requirements in practical federated deployments.

\newpage
\section{Notations Summary}

For clarity, we summarize the major notations used throughout the paper.

\begin{table}[h!]
\centering
\small
\begin{tabular}{ll}
\hline
Symbol & Definition\\
\hline

$N$ 
& Number of clients in the federated system\\

$i\in[N]$
& Index of a client\\

$D_i$
& Local dataset held by client $i$\\

$\mathcal{D}_i$
& Local data distribution of client $i$\\

$D$
& Global dataset, $D=\bigcup_{i=1}^{N}D_i$\\

$\mathcal{D}$
& Global data distribution,
$\mathcal{D}=\frac1N\sum_i\mathcal D_i$\\

$d$
& Input dimension\\

$c$
& Representation dimension of the encoder\\

$x$
& Input sample in $\mathbb{R}^{d}$\\

$e_k$
& $k$-th standard basis vector of $\mathbb{R}^{d}$\\

$\rho_i$
& Rare class index of client $i$\\

$q^{(\cdot,k)}$
& Bernoulli indicator controlling cross-client semantic interference\\

$\tau$
& Strength of cross-client semantic interference\\

$\mu$
& Scale of Gaussian noise\\

$\xi$
& Gaussian noise vector,
$\xi\sim\mathcal N(0,I_d)$\\

$m$
& Binary masking vector\\

$m_j$
& Mask indicator of the $j$-th coordinate\\

$\pi$
& General masking policy for sampling $m$\\

$x_{\rm vis}$
& Visible component,
$x\odot m$\\

$x_{\rm msk}$
& Masked component,
$x\odot(1-m)$\\
\hline
\end{tabular}

\vspace{1cm}
\begin{tabular}{ll}
\hline

$W$
& Linear encoder matrix in $\mathbb R^{c\times d}$\\

$W_e,W_d$
& Encoder and decoder matrices in linear MIM analysis\\

$\mathcal{S}_W$
& Row space of the encoder $W$\\

$\Pi_{\mathcal S_W}$
& Orthogonal projection onto $\mathcal S_W$\\

$\mathbf v_x$
& Vectorized input representation,
$\operatorname{vec}(x)$\\

$\mathbf v_m$
& Vectorized mask representation,
$\operatorname{vec}(m)$\\

$\mathbf v_{1-m}$
& Vectorized complementary mask,
$\operatorname{vec}(1-m)$\\

$\bar{\mathbf v}$
& Global mean vector of input representations\\

$\Phi(x,m;W)$
& Masking-induced deviation term in the FedMIM upper bound\\

$\mathbf C$
& Data second-moment matrix\\

$\mathbf M_{\rm dev}^{\pi}$
& Policy-dependent deviation matrix induced by masking policy $\pi$\\

$\Delta^\pi(W)$
& Effective policy-induced deviation,
$\operatorname{tr}(W^\top W\mathbf M_{\rm dev}^{\pi})$\\

$\zeta$
& Positive constant used in upper-bound derivation\\

$\gamma$
& Isotropic shift term induced by the global mean component\\

$\mathbf X^\pi$
& Stationary matrix including the isotropic shift\\

$\widetilde{\mathbf X}^{\pi}$
& Shift-invariant stationary matrix,
$\mathbf C-\mathbf M_{\rm dev}^{\pi}$\\

$\lambda_j^\pi$
& $j$-th largest eigenvalue of $\widetilde{\mathbf X}^{\pi}$\\

$u_j^\pi$
& Corresponding eigenvector of $\widetilde{\mathbf X}^{\pi}$\\

$r(W)$
& Representability vector of encoder $W$\\

$r_k(W)$
& Representability score of semantic direction $e_k$\\

\hline
\end{tabular}
\caption{General notation used in problem formulation and theoretical analysis..}
\label{tab:notation_general}
\end{table}

We also show the summary of the notations defined for introducing FedProtoMask.

\begin{table}[h!]
\centering
\begin{tabular}{ll}
\hline
Symbol & Definition\\
\hline

$t$
& Communication round index\\

$\mathcal S_t$
& Participating client set at round $t$\\

$L$
& Number of image patches\\

$j$
& Sample index on a client\\

$\ell$
& Patch position index\\

$h_{i,j,\ell}^{t}$
& Representation of patch $\ell$ 
from sample $j$ on client $i$\\

$Q$
& Number of prototypes maintained for each patch position\\

$q$
& Prototype index\\

$p_{i,q,\ell}^{t}$
& Local prototype of client $i$\\

$\widetilde p_{i,q,\ell}^{t}$
& Prototype initialization/reference before updating\\

$g_{q,\ell}^{t}$
& Global prototype aggregated by the server\\

$G^t$
& Global prototype set at round $t$\\

$a_{i,j,\ell}^{t}$
& Prototype assignment index\\

$s_{i,j,\ell}^{t}$
& Prototype-guided masking score\\

$\operatorname{Norm}(\cdot)$
& Patch-wise score normalization\\

$\sigma(\cdot)$
& Sigmoid function\\

$u_{i,j,\ell}^{t}$
& Random masking noise sampled from $\mathcal U(0,1)$\\

$\alpha_t$
& Time-dependent guidance coefficient\\

$p_{\rm mask}$
& Masking ratio\\

$\mathcal H_{i,j}^{t}$
& Masked patch set selected by PGM\\

$\tilde q_{i,j,\ell}^{t}$
& Query vector in ARW attention\\

$\tilde k_{q,\ell}^{t}$
& Prototype key vector\\

$\tilde v_{q,\ell}^{t}$
& Prototype value vector\\

$d_a$
& Attention dimension\\

$\nu_{i,j,\ell}^{t}$
& Adaptive reconstruction weight\\

$\varepsilon_{i,j,\ell}^{t}$
& Patch reconstruction error\\

$\psi_w$
& Lightweight weighting head\\

\hline
\end{tabular}
\caption{Notation used in FedProtoMask.}
\label{tab:notation_method}
\end{table}

\clearpage
\section{Full Proofs for Theoretical Analysis}
\label{sec_appendix_proof}

\subsection{Problem Setup}

\textbf{Federated Setting with Heterogeneous Data.}
Federated self-supervised learning aims to learn shared representations from multiple distributed unlabeled datasets while keeping local data on individual clients. Consider a federated system with $N$ clients, where client $i\in[N]$ holds a local dataset $D_i$ sampled from an underlying local distribution $\mathcal{D}_i$. The corresponding global distribution is defined as
\begin{equation}
\mathcal{D}
=
\frac{1}{N}
\sum_{i=1}^{N}
\mathcal{D}_i .
\end{equation}
In practical federated environments, local distributions are generally heterogeneous because different clients may observe distinct semantic categories or data sources. To make such non-IID heterogeneity analytically tractable, we follow simplified latent-class constructions commonly adopted in theoretical studies of distributed representation learning under heterogeneous data~\cite{wang2022does,liu2022self,chen2026understanding}.

We instantiate this heterogeneity through a latent-class model with $2N$ classes. For each client $i$, the local distribution $\mathcal{D}_i$ is dominated by two client-specific classes indexed by $2i-1$ and $2i$, while a small fraction of samples are drawn from an additional rare class $\rho_i\in[2N]\setminus\{2i-1,2i\}$. Let $d>0$ be a sufficiently large integer. For an input sample $x\in\mathbb{R}^{d}$, let $e_1,\ldots,e_d$ denote the standard unit basis vectors of $\mathbb{R}^{d}$, where $2N\le d$. The first $N$ basis directions represent client-specific dominant semantic components. Samples from the two dominant classes of client $i$ are generated as
\begin{equation}
x^{(2i-1)}
=
e_i
-
\sum_{k=1,k\neq i}^{N}
q^{(2i-1,k)}\tau e_k
+
\mu\xi^{(2i-1)},
\end{equation}
and
\begin{equation}
x^{(2i)}
=
-e_i
-
\sum_{k=1,k\neq i}^{N}
q^{(2i,k)}\tau e_k
+
\mu\xi^{(2i)} ,
\end{equation}
where $\tau>0$ controls the cross-client semantic interference and $\mu>0$ controls the Gaussian noise magnitude. The variables $q^{(2i-1,k)}$ and $q^{(2i,k)}$ are independently sampled from $\operatorname{Bernoulli}(1/2)$, and
\begin{equation}
\xi^{(2i-1)},\xi^{(2i)}
\sim
\mathcal{N}(0,I_d).
\end{equation}
Samples from the rare class are generated as
\begin{equation}
x^{(\rho_i)}
=
e_{\rho_i}
+
\mu\xi^{(\rho_i)},
\end{equation}
where $\xi^{(\rho_i)}\sim\mathcal{N}(0,I_d)$.

The two dominant classes on each client contain the same number of samples and both grow polynomially with $d$, whereas the rare class contains only $O(d^\alpha)$ samples with $\alpha\in(0,1)$. We further assume balanced local dataset sizes across clients, i.e.,
\begin{equation}
|D_1|
=
|D_2|
=
\cdots
=
|D_N|.
\end{equation}
This construction captures the essential characteristics of federated non-IID representation learning, where different clients contain distinct dominant semantic directions and cross-client interference induces representation inconsistency. Based on this heterogeneous data model, we next formulate federated MIM under a general masking policy.

\noindent \textbf{Federated MIM under a General Masking Policy.}
Given the heterogeneous client distributions defined above, we formulate federated MIM under a general masking policy. For an input sample $x\in\mathbb{R}^{d}$, let $m\in\{0,1\}^{d}$ denote a binary mask, where $m_j=1$ indicates that the $j$-th entry is visible and $m_j=0$ indicates that it is masked. We use $\pi$ to denote the masking policy that determines how $m$ is sampled. In its most general form, the mask is sampled according to $m\sim\pi(\cdot)$, allowing different masking strategies to be represented by different choices of $\pi$. Accordingly, we define
\begin{equation}
x_{\mathrm{vis}}=x\odot m,
\qquad
x_{\mathrm{msk}}=x\odot(1-m),
\end{equation}
where $\odot$ denotes the Hadamard product and
\begin{equation}
x_{\mathrm{vis}}+x_{\mathrm{msk}}=x .
\end{equation}

Following standard MIM methods~\cite{bao2021beit,xie2022simmim,he2022masked}, the model learns representations by reconstructing the masked content from the visible input. Let $f_e$ and $f_d$ denote the encoder and decoder, respectively. Under masking policy $\pi$, the local reconstruction objective on client $i$ is defined as
\begin{equation}
\mathcal{L}_{\mathrm{rec}}^{(i),\pi}
=
\mathbb{E}_{x\sim\mathcal{D}_i}
\mathbb{E}_{m\sim\pi(\cdot)}
\left[
\left\|
f_d\left(f_e(x_{\mathrm{vis}})\right)
-
x_{\mathrm{msk}}
\right\|_2^2
\right].
\end{equation}
For theoretical analysis, we consider a linear encoder-decoder formulation with $f_e(x)=W_e x$ and $f_d(z)=W_d z$, where $W_e\in\mathbb{R}^{c\times d}$ and $W_d\in\mathbb{R}^{d\times c}$. The reconstruction objective then becomes
\begin{equation}
\mathcal{L}_{\mathrm{rec}}^{(i),\pi}
=
\mathbb{E}_{x\sim\mathcal{D}_i}
\mathbb{E}_{m\sim\pi(\cdot)}
\left[
\left\|
W_dW_e(x_{\mathrm{vis}})
-
x_{\mathrm{msk}}
\right\|_2^2
\right].
\end{equation}
Although this objective directly captures the reconstruction behavior of MIM, analyzing the coupled encoder-decoder product $W_dW_e$ is less transparent for studying the learned representation space. Prior theoretical studies have shown that MIM reconstruction admits an alignment interpretation between visible and masked views in the representation space~\cite{zhang2022mask,kong2019mutual,chen2026understanding}. Following this perspective, we focus on the encoder-induced representation geometry and use an alignment-style objective as a tractable surrogate of local MIM. Letting $W:=W_e\in\mathbb{R}^{c\times d}$, we write
\begin{equation}
\mathcal{L}_{\mathrm{MIM}}^{(i),\pi}(W)
=
-
\mathbb{E}_{x\sim\mathcal{D}_i}
\mathbb{E}_{m\sim\pi(\cdot)}
\left[
\left(Wx_{\mathrm{vis}}\right)^\top
\left(Wx_{\mathrm{msk}}\right)
\right]
+
\frac{1}{2}
\left\|
W^\top W
\right\|_F^2 .
\end{equation}
The first term promotes agreement between the representations of visible and masked parts, while the regularization term $\|W^\top W\|_F^2$ yields a well-posed quadratic objective and enables direct analysis of the learned representation subspace.

Then considering the standard federated optimization objective \cite{tang2022gossipfl, mcmahan2017communication}, the central server performs aggregation to obtain the global update. Therefore, the global MIM objective under masking policy $\pi$ is defined as the average of local objectives:
\begin{equation}
\mathcal{L}^{\pi}_{\mathrm{FedMIM}}(W)
=
\frac{1}{N}
\sum_{i=1}^{N}
\mathcal{L}_{\mathrm{MIM}}^{(i),\pi}(W).
\end{equation}
Equivalently, the global objective can be written as
\begin{equation}
\small
\begin{aligned}
\mathcal{L}^{\pi}_{\mathrm{FedMIM}}(W)
&=
-
\frac{1}{N}
\sum_{i=1}^{N}
\mathbb{E}_{x\sim\mathcal{D}_i}
\mathbb{E}_{m\sim\pi(\cdot)}
\left[
\left(Wx_{\mathrm{vis}}\right)^\top
\left(Wx_{\mathrm{msk}}\right)
\right]
+
\frac{1}{2}
\left\|
W^\top W
\right\|_F^2 .
\end{aligned}
\end{equation}
This objective serves as the basis for our theoretical analysis of federated MIM under heterogeneous client data. Different masking strategies correspond to different choices of $\pi$, including random masking $\pi^R$ and guided masking $\pi^G$.

\subsection{Formal Assumptions}

To complete the problem formulation and facilitate the subsequent theoretical derivations, we introduce the assumptions required for characterizing the representation geometry induced by federated MIM. These assumptions are mild conditions commonly adopted in theoretical analyses of federated and self-supervised representation learning, and they allow us to explicitly connect the learned encoder subspace with the masking-policy-induced representation structure.

\begin{assumption}
\label{assum_local_independence}
(Independent Sampling.) 
For each client $i\in[N]$, samples in the local dataset $D_i$ are independently drawn from the corresponding local distribution $\mathcal{D}_i$.
\end{assumption}

\begin{remark}
This assumption follows the standard independent sampling condition used in theoretical studies of federated learning and representation learning~\cite{wang2022does,tang2022gossipfl,sun2024understand,chen2026understanding}. It ensures that the statistical behavior of each local dataset is determined by its underlying client-specific distribution $\mathcal{D}_i$. Therefore, the heterogeneity considered in our analysis originates from distribution differences among clients rather than additional dependencies among sampled data points.
\end{remark}

\begin{assumption}
\label{assum_non_collapsed}
(Non-collapsed Representation.) 
The learned linear encoder matrix $W\in\mathbb{R}^{c\times d}$ satisfies the full row-rank condition:
\begin{equation}
\operatorname{rank}(W)=c,
\end{equation}
where $c\le d$ denotes the representation dimension.
\end{assumption}

\begin{remark}
This assumption excludes the degenerate case where the encoder collapses into a lower-dimensional subspace. It is commonly used when analyzing the geometry of learned linear representations \cite{liu2022self, wang2022does, chen2026understanding}, as the stationary condition of the quadratic objective characterizes the row space of the encoder. Under this condition, the learned representation subspace can be directly related to the eigenstructure of the policy-dependent matrix induced by the masking strategy. Note that this assumption does not impose a specific semantic structure on the learned representation. It only ensures that the encoder preserves a non-trivial $c$-dimensional representation space for theoretical characterization.
\end{remark}

\newpage
\subsection{Proof of the Impact of Masking Policy for Federated MIM}

\begin{lemma}[General Upper Bound for FedMIM]
\label{app:lem:fedmim_upper_bound}
For any masking policy $\pi$, any fixed embedding matrix
$W\in\mathbb{R}^{c\times d}$, and any $\zeta>0$, the global FedMIM objective satisfies
\begin{equation}
\begin{aligned}
\mathcal{L}_{\mathrm{FedMIM}}^{\pi}(W)
\leq
&
-
\frac{1}{2N}
\sum_{i=1}^{N}
\mathbb{E}_{x\sim\mathcal{D}_i}
\left[
\mathbf{v}_x^{\intercal}
W^{\intercal}W
\mathbf{v}_x
\right]
\\
&
+
\frac{1+\zeta}{2N}
\sum_{i=1}^{N}
\mathbb{E}_{x\sim\mathcal{D}_i}
\mathbb{E}_{m\sim\pi}
[
\Phi(x,m;W)
]
\\
&
+
\frac{1}{2}
\left(
1+\frac{1}{\zeta}
\right)
\operatorname{tr}
\left(
W^{\intercal}W
\|\bar{\mathbf v}\|_2^2I
\right)
+
\frac12
\|W^{\intercal}W\|_F^2 .
\end{aligned}
\end{equation}
where
\[
\mathbf v_x=\operatorname{vec}(x),
\qquad
\mathbf v_m=\operatorname{vec}(m),
\]
and
\[
\bar{\mathbf v}
=
\frac1N
\sum_{i=1}^{N}
\mathbb E_{x\sim\mathcal D_i}
[\mathbf v_x].
\]
The deviation term is defined as
\begin{equation}
\begin{aligned}
\Phi(x,m;W)
=
&
(\mathbf v_x-\bar{\mathbf v})^{\intercal}
\operatorname{diag}(\mathbf v_m)
W^{\intercal}W
\operatorname{diag}(\mathbf v_m)
(\mathbf v_x-\bar{\mathbf v})
\\
&
+
(\mathbf v_x-\bar{\mathbf v})^{\intercal}
\operatorname{diag}(\mathbf v_{1-m})
W^{\intercal}W
\operatorname{diag}(\mathbf v_{1-m})
(\mathbf v_x-\bar{\mathbf v}).
\end{aligned}
\end{equation}
\end{lemma}

\begin{proof}
According to the FedMIM objective defined in the problem setup, we have
\begin{equation}
\mathcal{L}_{\mathrm{FedMIM}}^\pi
=
-
\frac{1}{N}
\sum_{i=1}^{N}
\mathbb{E}_{x\sim\mathcal{D}_i}
\mathbb{E}_{m\sim \pi(\cdot)}
\left[
\left(W(x\odot m)\right)^\top
\left(W(x\odot(1-m))\right)
\right]
+
\frac{1}{2}
\left\|
W^\top W
\right\|_F^2 .
\end{equation}
Let
\begin{equation}
\mathbf{v}_x=\operatorname{vec}(x), 
\quad 
\mathbf{v}_m = \operatorname{vec}(m), 
\quad 
\mathbf{v}_{1-m} = \operatorname{vec}(1-m)
\end{equation}
denote the vectorized forms of $x$, $m$, and $1-m$, respectively. Then, by the definition of the Hadamard product, we have
\begin{equation}
\operatorname{vec}(x\odot m)
=
\operatorname{diag}(\mathbf{v}_m)\mathbf{v}_x,
\qquad
\operatorname{vec}(x\odot(1-m))
=
\operatorname{diag}(\mathbf{v}_{1-m})\mathbf{v}_x .
\end{equation}
Therefore,
\begin{equation}
\begin{aligned}
\mathcal{L}_{\mathrm{FedMIM}}^\pi
=
&-
\frac{1}{N}
\sum_{i=1}^{N}
\mathbb{E}_{x\sim\mathcal{D}_i}
\mathbb{E}_{m\sim \pi(\cdot)}
\left[
\left(
W\operatorname{diag}(\mathbf{v}_m)\mathbf{v}_x
\right)^{\intercal}
\left(
W\operatorname{diag}(\mathbf{v}_{1-m})\mathbf{v}_x
\right)
\right]
+
\frac{1}{2}
\left\|
W^{\intercal}W
\right\|^2_F .
\end{aligned}
\end{equation}
Then, the objective can be re-written as
\begin{equation}
\label{eq:new_fedmim_objective}
\begin{aligned}
\mathcal{L}_{\mathrm{FedMIM}}^\pi
&=
-
\frac{1}{N}
\sum_{i=1}^{N}
\mathbb{E}_{x\sim\mathcal{D}_i}
\mathbb{E}_{m\sim \pi(\cdot)}
\left[
\mathbf{v}_x^{\intercal}
\operatorname{diag}(\mathbf{v}_m)
W^{\intercal}W
\operatorname{diag}(\mathbf{v}_{1-m})
\mathbf{v}_x
\right]
+
\frac{1}{2}
\left\|
W^{\intercal}W
\right\|^2_F .
\end{aligned}
\end{equation}
Since $m$ and $1-m$ form two complementary masks, we have
\begin{equation}
\operatorname{diag}(\mathbf{v}_m)
+
\operatorname{diag}(\mathbf{v}_{1-m})
=
I.
\end{equation}
Therefore, by multiplying $\mathbf{v}_x$ to both side, this gives
\begin{equation}
\label{eq:vx_expansion}
\mathbf{v}_x
=
\operatorname{diag}(\mathbf{v}_m)\mathbf{v}_x
+
\operatorname{diag}(\mathbf{v}_{1-m})\mathbf{v}_x.
\end{equation}
Using the Eq.\eqref{eq:vx_expansion}, we obtain
\begin{equation}
\begin{aligned}
\mathbf{v}_x^{\intercal}
W^{\intercal}W
\mathbf{v}_x
=
&
\mathbf{v}_x^{\intercal}
\operatorname{diag}(\mathbf{v}_m)
W^{\intercal}W
\operatorname{diag}(\mathbf{v}_m)
\mathbf{v}_x
\\
&+
\mathbf{v}_x^{\intercal}
\operatorname{diag}(\mathbf{v}_{1-m})
W^{\intercal}W
\operatorname{diag}(\mathbf{v}_{1-m})
\mathbf{v}_x
\\
&+
\mathbf{v}_x^{\intercal}
\operatorname{diag}(\mathbf{v}_m)
W^{\intercal}W
\operatorname{diag}(\mathbf{v}_{1-m})
\mathbf{v}_x
\\
&+
\mathbf{v}_x^{\intercal}
\operatorname{diag}(\mathbf{v}_{1-m})
W^{\intercal}W
\operatorname{diag}(\mathbf{v}_m)
\mathbf{v}_x.
\end{aligned}
\end{equation}
Since $W^{\intercal}W$ is symmetric and the last two terms are scalars, we have
\begin{equation}
\begin{aligned}
&
\mathbf{v}_x^{\intercal}
\operatorname{diag}(\mathbf{v}_m)
W^{\intercal}W
\operatorname{diag}(\mathbf{v}_{1-m})
\mathbf{v}_x
=
\mathbf{v}_x^{\intercal}
\operatorname{diag}(\mathbf{v}_{1-m})
W^{\intercal}W
\operatorname{diag}(\mathbf{v}_m)
\mathbf{v}_x.
\end{aligned}
\end{equation}
It follows that
\begin{equation}
\begin{aligned}
\mathbf{v}_x^{\intercal}
\operatorname{diag}(\mathbf{v}_m)
W^{\intercal}W
\operatorname{diag}(\mathbf{v}_{1-m})
\mathbf{v}_x
&=
\frac{1}{2}
\mathbf{v}_x^{\intercal}
W^{\intercal}W
\mathbf{v}_x
\\
&\quad-
\frac{1}{2}
\mathbf{v}_x^{\intercal}
\operatorname{diag}(\mathbf{v}_m)
W^{\intercal}W
\operatorname{diag}(\mathbf{v}_m)
\mathbf{v}_x
\\
&\quad-
\frac{1}{2}
\mathbf{v}_x^{\intercal}
\operatorname{diag}(\mathbf{v}_{1-m})
W^{\intercal}W
\operatorname{diag}(\mathbf{v}_{1-m})
\mathbf{v}_x.
\end{aligned}
\end{equation}
Substituting the above equality into the FedMIM objective in Eq.\eqref{eq:new_fedmim_objective} gives
\begin{equation}
\begin{aligned}
\mathcal{L}_{\mathrm{FedMIM}}^{\pi}
=
&-
\frac{1}{2N}
\sum_{i=1}^{N}
\mathbb{E}_{x\sim\mathcal{D}_i}
\left[
\mathbf{v}_x^{\intercal}
W^{\intercal}W
\mathbf{v}_x
\right]
\\
&+
\frac{1}{2N}
\sum_{i=1}^{N}
\mathbb{E}_{x\sim\mathcal{D}_i}
\mathbb{E}_{m\sim\pi(\cdot)}
\Big[
\mathbf{v}_x^{\intercal}
\operatorname{diag}(\mathbf{v}_m)
W^{\intercal}W
\operatorname{diag}(\mathbf{v}_m)
\mathbf{v}_x
\\
&\hspace{4.7cm}
+
\mathbf{v}_x^{\intercal}
\operatorname{diag}(\mathbf{v}_{1-m})
W^{\intercal}W
\operatorname{diag}(\mathbf{v}_{1-m})
\mathbf{v}_x
\Big]
\\
&+
\frac{1}{2}
\left\|
W^{\intercal}W
\right\|_F^2.
\end{aligned}
\end{equation}
We next introduce the global mean vector across all client distributions as
\begin{equation}
\bar{\mathbf{v}}
=
\frac{1}{N}
\sum_{i=1}^{N}
\mathbb{E}_{x\sim\mathcal{D}_i}
\left[
\mathbf{v}_x
\right].
\end{equation}
For each sample $x$, we have
\begin{equation}
\mathbf{v}_x
=
\bar{\mathbf{v}}
+
\left(
\mathbf{v}_x-\bar{\mathbf{v}}
\right).
\end{equation}
For any $\zeta>0$, according to
\begin{equation}
\|a+b\|_2^2
\le
(1+\zeta)\|a\|_2^2
+
\left(
1+\frac{1}{\zeta}
\right)
\|b\|_2^2,
\end{equation}
the first masked energy term satisfies
\begin{equation}
\begin{aligned}
&
\mathbf{v}_x^{\intercal}
\operatorname{diag}(\mathbf{v}_m)
W^{\intercal}W
\operatorname{diag}(\mathbf{v}_m)
\mathbf{v}_x
\\
\le&
(1+\zeta)
\left(
\mathbf{v}_x-\bar{\mathbf{v}}
\right)^{\intercal}
\operatorname{diag}(\mathbf{v}_m)
W^{\intercal}W
\operatorname{diag}(\mathbf{v}_m)
\left(
\mathbf{v}_x-\bar{\mathbf{v}}
\right)
\\
&+
\left(
1+\frac{1}{\zeta}
\right)
\bar{\mathbf{v}}^{\intercal}
\operatorname{diag}(\mathbf{v}_m)
W^{\intercal}W
\operatorname{diag}(\mathbf{v}_m)
\bar{\mathbf{v}}.
\end{aligned}
\end{equation}
Similarly, the second masked energy term satisfies
\begin{equation}
\begin{aligned}
&
\mathbf{v}_x^{\intercal}
\operatorname{diag}(\mathbf{v}_{1-m})
W^{\intercal}W
\operatorname{diag}(\mathbf{v}_{1-m})
\mathbf{v}_x
\\
\le&
(1+\zeta)
\left(
\mathbf{v}_x-\bar{\mathbf{v}}
\right)^{\intercal}
\operatorname{diag}(\mathbf{v}_{1-m})
W^{\intercal}W
\operatorname{diag}(\mathbf{v}_{1-m})
\left(
\mathbf{v}_x-\bar{\mathbf{v}}
\right)
\\
&+
\left(
1+\frac{1}{\zeta}
\right)
\bar{\mathbf{v}}^{\intercal}
\operatorname{diag}(\mathbf{v}_{1-m})
W^{\intercal}W
\operatorname{diag}(\mathbf{v}_{1-m})
\bar{\mathbf{v}}.
\end{aligned}
\end{equation}
Moreover,
\begin{equation}
\begin{aligned}
&
\bar{\mathbf{v}}^{\intercal}
\operatorname{diag}(\mathbf{v}_m)
W^{\intercal}W
\operatorname{diag}(\mathbf{v}_m)
\bar{\mathbf{v}}
=
\left\|
W
\operatorname{diag}(\mathbf{v}_m)
\bar{\mathbf{v}}
\right\|_2^2
&\le
\|W\|_2^2
\left\|
\operatorname{diag}(\mathbf{v}_m)
\bar{\mathbf{v}}
\right\|_2^2.
\end{aligned}
\end{equation}
The same relation holds for the complementary mask $1-m$. Since $m$ and $1-m$ partition the coordinates of $\bar{\mathbf{v}}$, we have
\begin{equation}
\left\|
\operatorname{diag}(\mathbf{v}_m)
\bar{\mathbf{v}}
\right\|_2^2
+
\left\|
\operatorname{diag}(\mathbf{v}_{1-m})
\bar{\mathbf{v}}
\right\|_2^2
=
\left\|
\bar{\mathbf{v}}
\right\|_2^2.
\end{equation}
Therefore,
\begin{equation}
\begin{aligned}
&
\bar{\mathbf{v}}^{\intercal}
\operatorname{diag}(\mathbf{v}_m)
W^{\intercal}W
\operatorname{diag}(\mathbf{v}_m)
\bar{\mathbf{v}}
+
\bar{\mathbf{v}}^{\intercal}
\operatorname{diag}(\mathbf{v}_{1-m})
W^{\intercal}W
\operatorname{diag}(\mathbf{v}_{1-m})
\bar{\mathbf{v}}
\\
&\le
\|W\|_2^2
\left\|
\bar{\mathbf{v}}
\right\|_2^2
\\
&\le
\operatorname{tr}
\left(
W^{\intercal}W
\cdot
\left\|
\bar{\mathbf{v}}
\right\|_2^2 I
\right),
\end{aligned}
\end{equation}
where the last inequality follows from
$\|W\|_2^2=\lambda_{\max}(W^{\intercal}W)\le \operatorname{tr}(W^{\intercal}W)$. For a given sample $x$ and mask $m$, we define the global-deviation-aware masking score as
\begin{equation}
\begin{aligned}
\Phi(x,m;W)
=
&
\left(
\mathbf{v}_x-\bar{\mathbf{v}}
\right)^{\intercal}
\operatorname{diag}(\mathbf{v}_m)
W^{\intercal}W
\operatorname{diag}(\mathbf{v}_m)
\left(
\mathbf{v}_x-\bar{\mathbf{v}}
\right)
\\
&+
\left(
\mathbf{v}_x-\bar{\mathbf{v}}
\right)^{\intercal}
\operatorname{diag}(\mathbf{v}_{1-m})
W^{\intercal}W
\operatorname{diag}(\mathbf{v}_{1-m})
\left(
\mathbf{v}_x-\bar{\mathbf{v}}
\right).
\end{aligned}
\end{equation} 
Combining the above inequalities with the equivalent FedMIM objective, we obtain
\begin{equation}
\begin{aligned}
\mathcal{L}_{\mathrm{FedMIM}}^{\pi}(W)
\le
&-
\frac{1}{2N}
\sum_{i=1}^{N}
\mathbb{E}_{x\sim\mathcal{D}_i}
\left[
\mathbf{v}_x^{\intercal}
W^{\intercal}W
\mathbf{v}_x
\right]
\\
&+
\frac{1+\zeta}{2N}
\sum_{i=1}^{N}
\mathbb{E}_{x\sim\mathcal{D}_i}
\mathbb{E}_{m\sim\pi(\cdot)}
\left[
\Phi(x,m;W)
\right]
\\
&+
\frac{1}{2}
\left(
1+\frac{1}{\zeta}
\right)
\operatorname{tr}
\left(
W^{\intercal}W
\cdot
\left\|
\bar{\mathbf{v}}
\right\|_2^2 I
\right)
+
\frac{1}{2}
\left\|
W^{\intercal}W
\right\|_F^2 .
\end{aligned}
\end{equation}
The proof has been completed. 
\end{proof}

\begin{theorem}
\label{app:theorem_rep_fedmim_policy}
(Representability of Policy-induced FedMIM).
Under the established heterogeneous federated setup, let
$N=\Theta(d^{\frac{1}{20}})$, $\tau=d^{\frac{1}{5}}$, and
$\mu=d^{-\frac{1}{5}}$. 
For FedMIM trained with a masking policy $\pi$, let
$r^\pi=[r_1^\pi,\ldots,r_c^\pi]^\intercal$ be the representability vector induced by the row span of the optimal embedding matrix $W$. 
Then, with high probability, for any dominant coordinate $k\in[N]$,
\begin{equation}
\label{app:eq_theorem_rep_fedmim_policy}
\small
\begin{aligned}
&1 \ge r_k^\pi \ge  1
-
\frac{
e_k^{\intercal}
\mathbf M_{\mathrm{dev}}^\pi
e_k
+
O(d^{-\frac{2}{5}})
}{
\frac{1}{2}d^{\frac{2}{5}}
-
\frac{1}{2}d^{\frac{7}{20}}
+
\frac{1}{2}d^{-\frac{1}{20}}
+
O(d^{-\frac25})
},
\end{aligned}
\end{equation}
where
\begin{equation}
\begin{aligned}
\mathbf M_{\mathrm{dev}}^\pi
=
\frac{1+\zeta}{2N}
\sum_{i=1}^{N}
\mathbb{E}_{x\sim\mathcal D_i}
\mathbb{E}_{m\sim\pi(\cdot)}
& [
\operatorname{diag}(\mathbf v_m)
(\mathbf v_x-\bar{\mathbf v})
(\mathbf v_x-\bar{\mathbf v})^{\intercal}
\operatorname{diag}(\mathbf v_m)
\\ 
& \quad +
\operatorname{diag}(\mathbf v_{1-m})
(\mathbf v_x-\bar{\mathbf v})
(\mathbf v_x-\bar{\mathbf v})^{\intercal}
\operatorname{diag}(\mathbf v_{1-m})
].
\end{aligned}
\end{equation}
\end{theorem}

\begin{proof}
Based on Lemma~\ref{app:lem:fedmim_upper_bound}, we next derive the stationary condition induced by the upper-bound objective. 
Recall that
\begin{equation} \mathcal{L}_{\mathrm{FedMIM}}^{\pi}(W) \le \mathcal{B}(\mathcal{L}^{\pi}), \end{equation}
where $\mathcal{B}(\mathcal{L}^{\pi})$ represents the upper-bound objective. We first rewrite $\mathcal{B}(\mathcal{L}^{\pi})$ into a trace-quadratic form with respect to $W^{\intercal}W$. For the first term, we have
\begin{equation}
\begin{aligned}
-
\frac{1}{2N}
\sum_{i=1}^{N}
\mathbb{E}_{x\sim\mathcal{D}_i}
\left[
\mathbf{v}_x^{\intercal}
W^{\intercal}W
\mathbf{v}_x
\right]
=
-
\operatorname{tr}
\left(
W^{\intercal}W
\cdot
\frac{1}{2N}
\sum_{i=1}^{N}
\mathbb{E}_{x\sim\mathcal{D}_i}
\left[
\mathbf{v}_x\mathbf{v}_x^{\intercal}
\right]
\right).
\end{aligned}
\end{equation}
Let
\begin{equation}
\delta_x
=
\mathbf{v}_x-\bar{\mathbf{v}}.
\end{equation}
According to the definition of $\Phi(x,m;W)$, we have
\begin{equation}
\begin{aligned}
\Phi(x,m;W)
=
\operatorname{tr}
\Bigg(
W^{\intercal}W
\Big[
\operatorname{diag}(\mathbf{v}_m)
\delta_x\delta_x^{\intercal}
\operatorname{diag}(\mathbf{v}_m)
+
\operatorname{diag}(\mathbf{v}_{1-m})
\delta_x\delta_x^{\intercal}
\operatorname{diag}(\mathbf{v}_{1-m})
\Big]
\Bigg).
\end{aligned}
\end{equation}
Therefore, the global-deviation term can be written as
\begin{equation}
\begin{aligned}
\frac{1+\zeta}{2N}
\sum_{i=1}^{N}
\mathbb{E}_{x\sim\mathcal{D}_i}
\mathbb{E}_{m\sim\pi(\cdot)}
\left[
\Phi(x,m;W)
\right]
=
\operatorname{tr}
\Bigg(
W^{\intercal}W
\cdot
\frac{1+\zeta}{2N}
\sum_{i=1}^{N}
\mathbb{E}_{x\sim\mathcal{D}_i}
\mathbb{E}_{m\sim\pi(\cdot)}
\Big[
\phi(x,m)
\Big]
\Bigg),
\end{aligned}
\end{equation}
where $\phi(x,m) = \operatorname{diag}(\mathbf{v}_m)
\delta_x\delta_x^{\intercal}
\operatorname{diag}(\mathbf{v}_m)
+
\operatorname{diag}(\mathbf{v}_{1-m})
\delta_x\delta_x^{\intercal}
\operatorname{diag}(\mathbf{v}_{1-m}).$
Define
\begin{equation}
\mathbf{C}
=
\frac{1}{2N}
\sum_{i=1}^{N}
\mathbb{E}_{x\sim\mathcal{D}_i}
\left[
\mathbf{v}_x\mathbf{v}_x^{\intercal}
\right],
\end{equation}
\begin{equation}
\begin{aligned}
\mathbf{M}_{\mathrm{dev}}^{\pi}
=
\frac{1+\zeta}{2N}
\sum_{i=1}^{N}
\mathbb{E}_{x\sim\mathcal{D}_i}
\mathbb{E}_{m\sim\pi(\cdot)}
\Big[
\phi(x,m)
\Big].
\end{aligned}
\end{equation}
Thus, the upper-bound objective can be written as
\begin{equation}
\begin{aligned}
\mathcal{B}(\mathcal{L}^\pi)
=
&
-
\operatorname{tr}
\left(
W^{\intercal}W\mathbf{C}
\right)
+
\operatorname{tr}
\left(
W^{\intercal}W\mathbf{M}_{\mathrm{dev}}^{\pi}
\right)
\\
&+
\operatorname{tr}
\left(
W^{\intercal}W
\cdot
\frac{\zeta+1}{2\zeta}
\left\|
\bar{\mathbf{v}}
\right\|_2^2 I
\right)
+
\frac{1}{2}
\left\|
W^{\intercal}W
\right\|_F^2.
\end{aligned}
\end{equation}
We then derive the first-order stationary condition of this trace-quadratic objective. Since
$\mathbf{C}$ and $\mathbf{M}_{\mathrm{dev}}^{\pi}$ are symmetric matrices, we have
\begin{equation}
\begin{aligned}
\frac{\partial}{\partial W}
\operatorname{tr}
\left(
W^{\intercal}W\mathbf{C}
\right)
=
2W\mathbf{C},
\end{aligned}
\end{equation}
\begin{equation}
\begin{aligned}
\frac{\partial}{\partial W}
\operatorname{tr}
\left(
W^{\intercal}W\mathbf{M}_{\mathrm{dev}}^{\pi}
\right)
=
2W\mathbf{M}_{\mathrm{dev}}^{\pi}.
\end{aligned}
\end{equation}
Meanwhile,
\begin{equation}
\begin{aligned}
\frac{\partial}{\partial W}
\operatorname{tr}
\left(
W^{\intercal}W
\cdot
\frac{\zeta+1}{2\zeta}
\left\|
\bar{\mathbf{v}}
\right\|_2^2 I
\right)
=
2W \left(
\frac{\zeta+1}{2\zeta}
\left\|
\bar{\mathbf{v}}
\right\|_2^2 I
\right).
\end{aligned}
\end{equation}
Moreover, the derivative of the Frobenius regularization term is
\begin{equation}
\begin{aligned}
\frac{\partial}{\partial W}
\left(
\frac{1}{2}
\left\|
W^{\intercal}W
\right\|_F^2
\right)
=
2WW^{\intercal}W.
\end{aligned}
\end{equation}
Therefore, the gradient of $\mathcal{B}(\mathcal{L}^\pi)$ with respect to $W$ is
\begin{equation}
\begin{aligned}
\frac{\partial \mathcal{B}(\mathcal{L}^\pi)}
{\partial W}
=
-2W\mathbf{C}
+
2W\mathbf{M}_{\mathrm{dev}}^{\pi}
+
2W\left(
\frac{\zeta+1}{2\zeta}
\left\|
\bar{\mathbf{v}}
\right\|_2^2 I
\right)
+
2WW^{\intercal}W.
\end{aligned}
\end{equation}
Setting the gradient to zero gives
\begin{equation}
\begin{aligned}
-2W\mathbf{C}
+
2W\mathbf{M}_{\mathrm{dev}}^{\pi}
+
2W\left(
\frac{\zeta+1}{2\zeta}
\left\|
\bar{\mathbf{v}}
\right\|_2^2 I
\right)
+
2WW^{\intercal}W
=
0.
\end{aligned}
\end{equation}
Equivalently, we have
\begin{equation}
\begin{aligned}
W
\left(
\mathbf{C}
-
\mathbf{M}_{\mathrm{dev}}^{\pi}
-
\left(
\frac{\zeta+1}{2\zeta}
\left\|
\bar{\mathbf{v}}
\right\|_2^2 I
\right)
\right)
=
WW^{\intercal}W.
\end{aligned}
\end{equation}
Following the same stationary-matrix argument used in the standard MIM analysis, the above first-order condition implies that the learned Gram matrix $W^{\intercal}W$ is determined by the policy-induced matrix on the left-hand side. Therefore, under the Assumption \ref{assum_non_collapsed}, we obtain
\begin{equation}
\begin{aligned}
\mathbf{C}
-
\mathbf{M}_{\mathrm{dev}}^{\pi}
-
\left(
\frac{\zeta+1}{2\zeta}
\left\|
\bar{\mathbf{v}}
\right\|_2^2 I
\right)
=
W^{\intercal}W.
\end{aligned}
\end{equation}
Let $\mathbf{X}^{\pi}$ represent the left-hand side of the stationary equation, i.e.,
\begin{equation}
\mathbf X^\pi
=
\mathbf{C}
-
\mathbf{M}_{\mathrm{dev}}^{\pi}
-
\gamma I,
\qquad
\gamma
=
\frac{\zeta+1}{2\zeta}
\left\|
\bar{\mathbf{v}}
\right\|_2^2 .
\end{equation}
The scalar term $\gamma I$ is induced by the global-mean component in the upper-bound objective. 
Although this term shifts the eigenvalues of $\mathbf X^\pi$, it does not affect the fixed-dimensional representation subspace selected by $W$. 
To see this, let $P$ be any rank-$c$ orthogonal projector. The row span of the optimal embedding is characterized by the rank-$c$ subspace maximizing
\begin{equation}
\operatorname{tr}
\left(
P\mathbf X^\pi
\right).
\end{equation}
Substituting the expression of $\mathbf X^\pi$, we have
\begin{equation}
\begin{aligned}
\operatorname{tr}
\left(
P\mathbf X^\pi
\right)
&=
\operatorname{tr}
\left(
P
\left(
\mathbf C
-
\mathbf M_{\mathrm{dev}}^\pi
\right)
\right)
-
\gamma
\operatorname{tr}(P)
\\
&=
\operatorname{tr}
\left(
P
\left(
\mathbf C
-
\mathbf M_{\mathrm{dev}}^\pi
\right)
\right)
-
\gamma c .
\end{aligned}
\end{equation}
Since $c$ is fixed, the last term is constant over all feasible rank-$c$ projectors. Therefore, $\mathbf X^\pi$ and
\begin{equation}
\widetilde{\mathbf X}^{\pi}
=
\mathbf X^\pi+\gamma I
=
\mathbf C
-
\mathbf M_{\mathrm{dev}}^\pi
\end{equation}
select the same representation subspace. Hence, for the purpose of characterizing the representability vector, it is sufficient to analyze $\widetilde{\mathbf X}^{\pi}$. This step does not discard the global-mean contribution; it only uses the fact that this contribution is isotropic and policy-independent under fixed representation dimension. We next characterize the policy-independent data matrix $\mathbf C$ in $\widetilde{\mathbf X}^{\pi}$. According to the data generation process introduced above, for each client $i$, the local second-moment matrix satisfies
\begin{equation}
\mathbf C
=
\frac{1}{2N}
\sum_{i=1}^{N}
\mathbb{E}_{x\sim\mathcal{D}_i}
\left[
\mathbf{v}_x\mathbf{v}_x^{\intercal}
\right],
\end{equation}
we obtain
\begin{equation}
\begin{aligned}
\mathbf C
=
\operatorname{diag}
\Big(
&
\underbrace{
\frac{(N-1)d^{\frac{2}{5}}+1}{2N}
+
O(d^{-\frac{2}{5}}),
\ldots,
\frac{(N-1)d^{\frac{2}{5}}+1}{2N}
+
O(d^{-\frac{2}{5}})
}_{N\ \mathrm{terms}},
\\
&
\underbrace{
O(d^{-\frac{2}{5}}),
\ldots,
O(d^{-\frac{2}{5}})
}_{d-N\ \mathrm{terms}}
\Big).
\end{aligned}
\end{equation}
Substituting $N=d^{\frac{1}{20}}$ into the first $N$ diagonal entries gives
\begin{equation}
\begin{aligned}
\mathbf C
=
\operatorname{diag}
\Big(
&
\underbrace{
\frac{1}{2}d^{\frac{2}{5}}
-
\frac{1}{2}d^{\frac{7}{20}}
+
\frac{1}{2}d^{-\frac{1}{20}}
+
O(d^{-\frac{2}{5}}),
\ldots,
\frac{1}{2}d^{\frac{2}{5}}
-
\frac{1}{2}d^{\frac{7}{20}}
+
\frac{1}{2}d^{-\frac{1}{20}}
+
O(d^{-\frac{2}{5}})
}_{N\ \mathrm{terms}},
\\
&
\underbrace{
O(d^{-\frac{2}{5}}),
\ldots,
O(d^{-\frac{2}{5}})
}_{d-N\ \mathrm{terms}}
\Big).
\end{aligned}
\end{equation}
Combining these terms, the stationary matrix can be written as
\begin{equation}
\begin{aligned}
\widetilde{\mathbf X}^{\pi}
=
&
\mathbf C
-
\mathbf M_{\mathrm{dev}}^\pi
\\
=
&
\operatorname{diag}
\Big(
\underbrace{
a_d,
\ldots,
a_d
}_{N\ \mathrm{terms}},
\underbrace{
b_d,
\ldots,
b_d
}_{d-N\ \mathrm{terms}}
\Big)
-
\mathbf M_{\mathrm{dev}}^\pi,
\end{aligned}
\end{equation}
where
\begin{equation}
\begin{aligned}
a_d
=
&
\frac{1}{2}d^{\frac{2}{5}}
-
\frac{1}{2}d^{\frac{7}{20}}
+
\frac{1}{2}d^{-\frac{1}{20}}
+
O(d^{-\frac{2}{5}}),
\end{aligned}
\end{equation}
and
\begin{equation}
b_d
=
O(d^{-\frac{2}{5}}).
\end{equation}
Next, observe that, up to a positive scaling and an additive constant, the upper-bound objective can be rewritten as the following Frobenius-norm objective:
\begin{equation}
\begin{aligned}
\mathcal{B}(\mathcal{L}^{\pi})
\equiv
\left\|
\widetilde{\mathbf X}^{\pi}
-
W^{\intercal}W
\right\|_F^2,
\end{aligned}
\end{equation}
where
\begin{equation}
\begin{aligned}
\widetilde{\mathbf X}^{\pi}
=
&
\mathbf C
-
\mathbf M_{\mathrm{dev}}^\pi
\\
\end{aligned}
\end{equation}
Therefore, minimizing the upper-bound FedMIM objective is equivalent to solving the Frobenius-norm best rank-$c$ approximation problem for $\widetilde{\mathbf X}^{\pi}$. According to the Eckart--Young--Mirsky theorem \cite{eckart1936approximation}, the row span of the optimal $W\in\mathbb R^{c\times d}$ is given by the span of the eigenvectors corresponding to the first $c$ eigenvalues of $\widetilde{\mathbf X}^{\pi}$.
Denote the set of orthonormal eigenvectors of $\widetilde{\mathbf X}^{\pi}$ as
$\{u_1^\pi,\ldots,u_d^\pi\}$. We write
\begin{equation}
\widetilde{\mathbf X}^{\pi}
=
\sum_{j=1}^{d}
\lambda_j^\pi
u_j^\pi
(u_j^\pi)^{\intercal},
\end{equation}
where
$\lambda_j^\pi:=\lambda_j(\widetilde{\mathbf X}^{\pi})$ denotes the $j$-th largest eigenvalue of $\widetilde{\mathbf X}^{\pi}$.
Then, for any coordinate $e_k$ with $k\in[N]$, we have
\begin{equation}
\label{eq_inequality_x_pi}
\begin{aligned}
e_k^{\intercal} \widetilde{\mathbf X}^{\pi} e_k
&=
e_k^{\intercal}
\left(
\sum_{j=1}^{d}
\lambda_j^\pi
u_j^\pi
(u_j^\pi)^{\intercal}
\right)
e_k
\\
&=
\sum_{j=1}^{d}
\lambda_j^\pi
\left(
e_k^{\intercal}u_j^\pi
\right)^2
\\
&\le
\lambda_1^\pi
\sum_{j=1}^{d}
\left(
e_k^{\intercal}u_j^\pi
\right)^2 .
\end{aligned}
\end{equation}
On the other hand, based on the diagonal-scale characterization of the stationary matrix, the population counterpart of $\widetilde{\mathbf X}^{\pi}$ can be written as
\begin{equation}
\mathbb E[\widetilde{\mathbf X}^{\pi}]
=
\operatorname{diag}
\left(
\chi_1,\chi_2,\ldots,\chi_d
\right)
-
\mathbb E[\mathbf M_{\mathrm{dev}}^\pi],
\end{equation}
where the diagonal entries satisfy
\begin{equation}
\chi_k
=
\begin{cases}
\displaystyle
\frac{1}{2}d^{\frac{2}{5}}
-
\frac{1}{2}d^{\frac{7}{20}}
+
\frac{1}{2}d^{-\frac{1}{20}}
+
O(d^{-\frac25}),
&
k\in[N],
\\[1.2em]
\displaystyle
O(d^{-\frac25}),
&
k\in[d]\setminus[N].
\end{cases}
\end{equation}
Under the balanced local sample sizes setup and Assumption~\ref{assum_local_independence}, standard matrix concentration bounds imply that the empirical stationary matrix is concentrated around its population counterpart. In particular, after including the fluctuation induced by the policy-dependent deviation term, we have, with high probability,
\begin{equation}
\left\|
\widetilde{\mathbf X}^{\pi}
-
\mathbb E[\widetilde{\mathbf X}^{\pi}]
\right\|_2
\le
O\left(
d^{-\frac25}
\right).
\end{equation}
Building on Weyl's inequality, for each $k\in[d]$, we obtain
\begin{equation}
\label{eq_weyl_x_pi}
\begin{aligned}
\left|
\lambda_k
\left(
\widetilde{\mathbf X}^{\pi}
\right)
-
\lambda_k
\left(
\mathbb E[\widetilde{\mathbf X}^{\pi}]
\right)
\right|
&\le
\left\|
\widetilde{\mathbf X}^{\pi}
-
\mathbb E[\widetilde{\mathbf X}^{\pi}]
\right\|_2
\le
O\left(
d^{-\frac25}
\right).
\end{aligned}
\end{equation}
By combining the diagonal-scale characterization of $\mathbf C$, the definition of 
$\mathbf M_{\mathrm{dev}}^\pi$, and Eq.~\eqref{eq_inequality_x_pi}, we can derive the following lower bound for
$e_k^{\intercal}\mathbf X^\pi e_k$:
\begin{equation}
\label{eq_exe_x_pi_lower}
\begin{aligned}
e_k^{\intercal}\widetilde{\mathbf X}^{\pi} e_k
&=
e_k^{\intercal}\mathbb E[\widetilde{\mathbf X}^{\pi}]e_k
+
e_k^{\intercal}
\left(
\widetilde{\mathbf X}^{\pi}-\mathbb E[\widetilde{\mathbf X}^{\pi}]
\right)
e_k
\\
&\ge
\frac{1}{2}d^{\frac{2}{5}}
-
\frac{1}{2}d^{\frac{7}{20}}
+
\frac{1}{2}d^{-\frac{1}{20}}
-
e_k^{\intercal}
\mathbf M_{\mathrm{dev}}^\pi
e_k
-
O(d^{-\frac25}).
\end{aligned}
\end{equation}
Likewise, we obtain the corresponding upper bound as follows:
\begin{equation}
\label{eq_exe_x_pi_upper}
\begin{aligned}
e_k^{\intercal}\widetilde{\mathbf X}^{\pi} e_k
&=
e_k^{\intercal}\mathbb E[\widetilde{\mathbf X}^{\pi}]e_k
+
e_k^{\intercal}
\left(
\widetilde{\mathbf X}^{\pi}-\mathbb E[\widetilde{\mathbf X}^{\pi}]
\right)
e_k
\\
&\le
\frac{1}{2}d^{\frac{2}{5}}
-
\frac{1}{2}d^{\frac{7}{20}}
+
\frac{1}{2}d^{-\frac{1}{20}}
-
e_k^{\intercal}
\mathbf M_{\mathrm{dev}}^\pi
e_k
+
O(d^{-\frac25}).
\end{aligned}
\end{equation}
Moreover, we notice from Eqs.~\eqref{eq_inequality_x_pi}--\eqref{eq_exe_x_pi_upper} that the following statements hold for $\lambda_1^\pi$:
\begin{equation}
\label{eq_lambda_x_pi}
\begin{aligned}
\lambda_1^\pi
&\ge
\lambda_1
\left(
\mathbb E[\widetilde{\mathbf X}^{\pi}]
\right)
-
O(d^{-\frac25})
\\
&\ge
\frac{1}{2}d^{\frac{2}{5}}
-
\frac{1}{2}d^{\frac{7}{20}}
+
\frac{1}{2}d^{-\frac{1}{20}}
-
e_k^{\intercal}
\mathbf M_{\mathrm{dev}}^\pi
e_k
-
O(d^{-\frac25}),
\\[0.4em]
\lambda_1^\pi
&\le
\lambda_1
\left(
\mathbb E[\widetilde{\mathbf X}^{\pi}]
\right)
+
O(d^{-\frac25})
\\
&\le
\frac{1}{2}d^{\frac{2}{5}}
-
\frac{1}{2}d^{\frac{7}{20}}
+
\frac{1}{2}d^{-\frac{1}{20}}
+
O(d^{-\frac25}).
\end{aligned}
\end{equation}
Based on Eq.~\eqref{eq_inequality_x_pi} and with Eqs.~\eqref{eq_exe_x_pi_lower}--\eqref{eq_lambda_x_pi}, we further establish
\begin{equation}
\begin{aligned}
\sum_{j=1}^{d}
\left(
e_k^{\intercal}u_j^\pi
\right)^2
&\ge
\frac{
\frac{1}{2}d^{\frac{2}{5}}
-
\frac{1}{2}d^{\frac{7}{20}}
+
\frac{1}{2}d^{-\frac{1}{20}}
-
e_k^{\intercal}
\mathbf M_{\mathrm{dev}}^\pi
e_k
-
O(d^{-\frac25})
}{
\frac{1}{2}d^{\frac{2}{5}}
-
\frac{1}{2}d^{\frac{7}{20}}
+
\frac{1}{2}d^{-\frac{1}{20}}
+
O(d^{-\frac25})
}
\\
&=
1
-
\frac{
e_k^{\intercal}
\mathbf M_{\mathrm{dev}}^\pi
e_k
+
O(d^{-\frac25})
}{
\frac{1}{2}d^{\frac{2}{5}}
-
\frac{1}{2}d^{\frac{7}{20}}
+
\frac{1}{2}d^{-\frac{1}{20}}
+
O(d^{-\frac25})
},
\end{aligned}
\end{equation}
which completes the proof.
\end{proof}

\newpage
\subsection{Proof of the Representation Advantage Held by the Deviation-aware Guided Masking}
\begin{corollary}
\label{app:cor_guided_vs_random}
\textnormal{((Deviation-aware Guided Masking Improves the Worst-Case Representability Guarantee).}
Under the same setting as Theorem~\ref{theorem_rep_fedmim_policy}, let $\Delta^\pi(W)=\operatorname{tr}\left(
W^{\intercal}W\mathbf{M}_{\mathrm{dev}}^\pi\right)$ be the effective policy-induced deviation. Using the policy-independent control relation
\begin{equation}
\small
e_k^{\intercal}
\mathbf{M}_{\mathrm{dev}}^\pi
e_k
\le
C_\Delta
\Delta^\pi(W),
\end{equation}
where $C_\Delta>0$ is independent of the masking policy, the effective representability lower bound for $k\in[N]$ is
\begin{equation}
\small
r_k^\pi
\ge
\mathcal{R}^\pi
=
1
-
\frac{
C_\Delta\Delta^\pi(W)
+
O(d^{-\frac{2}{5}})
}{
\frac{1}{2}d^{\frac{2}{5}}
-
\frac{1}{2}d^{\frac{7}{20}}
+
\frac{1}{2}d^{-\frac{1}{20}}
+
O(d^{-\frac{2}{5}})
}.
\end{equation}
Comparing the guided policy $\pi^G$ with the random masking policy $\pi^R$, we further obtain
\begin{equation}
\small
\mathcal{R}^G-\mathcal{R}^R
=
\frac{
C_\Delta
\left(
\Delta^R(W)-\Delta^G(W)
\right)
}{
\frac{1}{2}d^{\frac{2}{5}}
-
\frac{1}{2}d^{\frac{7}{20}}
+
\frac{1}{2}d^{-\frac{1}{20}}
+
O(d^{-\frac{2}{5}})
}
\ge
0.
\end{equation}
\end{corollary}

\begin{proof}
We next compare the policy-induced global-deviation term under random masking and guided masking. Let $\pi^R$ denote the random masking policy, and define
\begin{equation}
\bar{\Phi}^{R}(x;W)
=
\mathbb{E}_{m\sim\pi^R}
\left[
\Phi(x,m;W)
\right].
\end{equation}
Based on $\pi^R$, we construct the guided masking policy as
\begin{equation}
\pi^G(m|x)
=
\pi^R(m)
\left[
1+
\kappa
\left(
\bar{\Phi}^{R}(x;W)
-
\Phi(x,m;W)
\right)
\right],
\end{equation}
where $\kappa>0$ controls the strength of guidance and is selected within the feasible range of the probability reweighting. When all candidate masks have the same global-deviation-aware score, i.e.,
\begin{equation}
\Phi(x,m;W)
=
\bar{\Phi}^{R}(x;W),
\qquad
\forall m,
\end{equation}
the guided policy degenerates to random masking:
\begin{equation}
\pi^G(m|x)
=
\pi^R(m).
\end{equation}
Thus, random masking is a special case of guided masking when the score provides no discriminative information. For any fixed sample $x$, we compare the expected global-deviation-aware score under $\pi^R$ and $\pi^G$:
\begin{equation}
\begin{aligned}
&
\mathbb{E}_{m\sim\pi^G(\cdot|x)}
\left[
\Phi(x,m;W)
\right]
\\
=&
\sum_m
\pi^R(m)
\left[
1+
\kappa
\left(
\bar{\Phi}^{R}(x;W)
-
\Phi(x,m;W)
\right)
\right]
\Phi(x,m;W)
\\
=&
\mathbb{E}_{m\sim\pi^R}
\left[
\Phi(x,m;W)
\right]
-
\kappa
\mathbb{E}_{m\sim\pi^R}
\left[
\Phi(x,m;W)
\left(
\Phi(x,m;W)
-
\bar{\Phi}^{R}(x;W)
\right)
\right].
\end{aligned}
\end{equation}
Since
\begin{equation}
\begin{aligned}
&
\mathbb{E}_{m\sim\pi^R}
\left[
\Phi(x,m;W)
\left(
\Phi(x,m;W)
-
\bar{\Phi}^{R}(x;W)
\right)
\right]
\\
=&
\mathbb{E}_{m\sim\pi^R}
\left[
\Phi^2(x,m;W)
\right]
-
\left(
\mathbb{E}_{m\sim\pi^R}
\left[
\Phi(x,m;W)
\right]
\right)^2
\\
=&
\operatorname{Var}_{m\sim\pi^R}
\left(
\Phi(x,m;W)
\right),
\end{aligned}
\end{equation}
we obtain
\begin{equation}
\begin{aligned}
&
\mathbb{E}_{m\sim\pi^G(\cdot|x)}
\left[
\Phi(x,m;W)
\right]
-
\mathbb{E}_{m\sim\pi^R}
\left[
\Phi(x,m;W)
\right]
=
-\kappa
\operatorname{Var}_{m\sim\pi^R}
\left(
\Phi(x,m;W)
\right)
\le 0.
\end{aligned}
\end{equation}
Then, to compare different masking policies through the general representation lower bound, we further introduce the effective policy-induced deviation
\begin{equation}
\Delta^\pi(W)
=
\operatorname{tr}
\left(
W^{\intercal}W
\mathbf M_{\mathrm{dev}}^\pi
\right).
\end{equation}
This quantity is exactly the mask-induced deviation energy appearing in the upper-bound objective. Indeed, by the definitions of $\mathbf M_{\mathrm{dev}}^\pi$ and $\Phi(x,m;W)$, we have
\begin{equation}
\begin{aligned}
\Delta^\pi(W)
=
\frac{1+\zeta}{2N}
\sum_{i=1}^{N}
\mathbb E_{x\sim\mathcal D_i}
\mathbb E_{m\sim\pi(\cdot|x)}
\left[
\Phi(x,m;W)
\right].
\end{aligned}
\end{equation}
For comparison across masking policies, we use the effective deviation as a policy-level upper control of the coordinate-wise deviation on the dominant directions:
\begin{equation}
e_k^{\intercal}\mathbf M_{\mathrm{dev}}^\pi e_k
\le
C_\Delta
\Delta^\pi(W),
\qquad k\in[N],
\end{equation}
where $C_\Delta>0$ is independent of the masking policy. Combining this relation with Theorem~\ref{theorem_rep_fedmim_policy}, we obtain the following effective lower bound:
\begin{equation}
r_k^\pi
\ge
1
-
\frac{
C_\Delta\Delta^\pi(W)
+
O(d^{-\frac25})
}{
\frac{1}{2}d^{\frac25}
-
\frac{1}{2}d^{\frac{7}{20}}
+
\frac{1}{2}d^{-\frac{1}{20}}
+
O(d^{-\frac25})
},
\qquad k\in[N].
\end{equation} 
Therefore, the corresponding lower bounds under random masking and guided masking are
\begin{equation}
\mathcal R_k^R
=
1
-
\frac{
C_\Delta\Delta^R(W)
+
O(d^{-\frac25})
}{
\frac{1}{2}d^{\frac25}
-
\frac{1}{2}d^{\frac{7}{20}}
+
\frac{1}{2}d^{-\frac{1}{20}}
+
O(d^{-\frac25})
},
\end{equation}
and
\begin{equation}
\mathcal R_k^G
=
1
-
\frac{
C_\Delta\Delta^G(W)
+
O(d^{-\frac25})
}{
\frac{1}{2}d^{\frac25}
-
\frac{1}{2}d^{\frac{7}{20}}
+
\frac{1}{2}d^{-\frac{1}{20}}
+
O(d^{-\frac25})
}.
\end{equation}
Consequently, according to $\Delta^G(W)\le\Delta^R(W)$, we have
\begin{equation}
\begin{aligned}
\mathcal R_k^G-\mathcal R_k^R
=
\frac{
C_\Delta
\left(
\Delta^R(W)-\Delta^G(W)
\right)
}{
\frac{1}{2}d^{\frac25}
-
\frac{1}{2}d^{\frac{7}{20}}
+
\frac{1}{2}d^{-\frac{1}{20}}
+
O(d^{-\frac25})
}
\ge 0.
\end{aligned}
\end{equation}
This completes the proof.
\end{proof}


\end{document}